\documentclass[10pt,twocolumn,letterpaper]{article}

\usepackage{cvpr}              

\usepackage[T1]{fontenc}
\usepackage{times}
\usepackage{microtype}
\usepackage{epsfig}
\usepackage{graphicx}
\usepackage{amsmath}
\usepackage{amssymb}
\usepackage{booktabs}
\usepackage{multirow}
\usepackage{tabularx}
\usepackage{adjustbox}
\usepackage{soul}
\usepackage{tikz}
\usepackage{inconsolata}
\usepackage{pifont}
\usepackage{colortbl}
\usepackage{dblfloatfix}

\usepackage{listings}
\usepackage[many,listings]{tcolorbox}
\tcbuselibrary{skins,breakable,listings}

\sethlcolor{yellow!30}

\newtcblisting[auto counter,
               list inside=mylistings
              ]{mylisting}[3][]{
    enhanced,
    sharp corners,
    boxrule=0.5pt,
    colframe=gray!60!black,
    colback=gray!5!white,
    coltitle=white,
    fonttitle=\bfseries\footnotesize,
    label=#2,
    title={
        \raisebox{-0.3ex}{\footnotesize Listing~\thetcbcounter} \quad #3
    },
    listing options={
        basicstyle=\ttfamily\scriptsize,
        keywordstyle=\color{blue!80!black}\bfseries,
        stringstyle=\color{red!70!black},
        commentstyle=\color{gray},
        showstringspaces=false,
        columns=flexible,
        keepspaces=true,
        breaklines=true,
    },
    left=6pt,
    right=6pt,
    top=2pt,
    bottom=2pt,
    listing only,
    #1
}

\newcommand{\sysname}{\textit{AgenticST}\xspace}

\providecommand{\stlabel}[2]{\node[anchor=south,inner sep=0pt,font=\footnotesize]
  at ([xshift=#1\linewidth,yshift=1.5pt]fig.north west) {#2};}

\definecolor{cvprblue}{rgb}{0.21,0.49,0.74}
\usepackage[pagebackref,breaklinks,colorlinks,allcolors=cvprblue]{hyperref}

\def\confName{CVPR}
\def\confYear{2027}

\title{AgenticST: Rethinking Style Transfer with Multi-Agent Collaboration}

\author{
Shiwen Wang$^{1}$ \quad
Xinzhe Wei$^{2}$ \quad
Yuxin Zhang$^{3}$ \quad
Xincan Wang$^{4}$\\
Fuzhang Wu$^{5}$ \quad
Tong-Yee Lee$^{6}$ \quad
Weiming Dong$^{7}$\thanks{Corresponding author: Weiming Dong.}\\
{\tt\small weiming.dong@ia.ac.cn}
}

\begin{document}

\twocolumn[{%
\renewcommand\twocolumn[1][]{#1}%
\maketitle
\begin{center}
    \centering
    \captionsetup{type=figure}
    \vspace{-1.5em}
    \includegraphics[width=\linewidth]{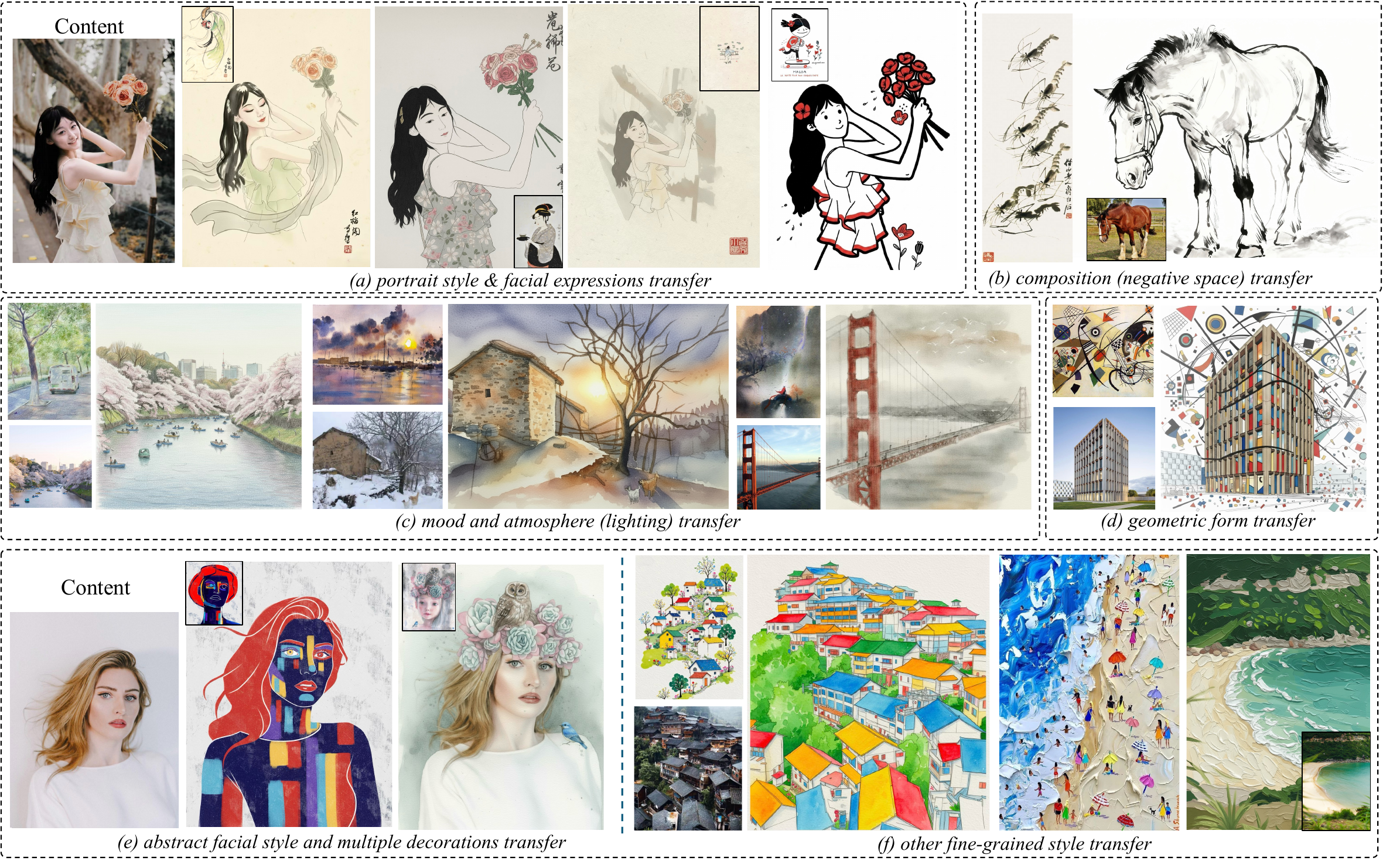}
    \vspace{-1.8em}
    \captionof{figure}{Qualitative overview of \sysname across portrait rendering, composition, geometric form, decorative pattern, texture, mood, and lighting. Our framework supports both strict geometric preservation and expressive harmonization via declarative policies (detailed in supplement).}
    \label{fig:teaser}
    \vspace{0.8em}
\end{center}%
}]

\footnotetext[1]{The University of Hong Kong}
\footnotetext[2]{Institute of Computing Technology, Chinese Academy of Sciences}
\footnotetext[3]{ByteDance Inc.}
\footnotetext[4]{Shanghai Theatre Academy}
\footnotetext[5]{Institute of Software, Chinese Academy of Sciences}
\footnotetext[6]{National Cheng Kung University}
\footnotetext[7]{Institute of Automation, Chinese Academy of Sciences}

\begin{abstract}
Despite the remarkable progress in arbitrary image style transfer (AST), transferring high-level style attributes, such as compositional layout, decorative motifs, and overall mood and atmosphere, in artistic settings remains challenging. Inspired by the human painting process, we introduce \sysname, a novel agentic framework targeting complex, professional-grade scenarios that recasts style transfer as a multi-stage, LLM-orchestrated workflow that analyzes, plans, executes, and critiques. Leveraging multi-modal large language models and dynamic multi-agent collaboration, \sysname comprises: (1) a task-aware agent with extensible rule injection to accommodate user-specific constraints and a broader spectrum of stylistic objectives; (2) an orchestrator that tailors a Dynamic Multi-Agent Graph (DyMAG) to perform comprehensive case analysis, such as compositional analysis, ornament extraction, and semantic matching, constructing case-specific transfer plans; and (3) a closed-loop multi-agent mechanism for iterative execution and reflection. \sysname achieves state-of-the-art performance on challenging cases, particularly in transferring high-level style attributes and enabling content-aware stylization.
\end{abstract}

\providecommand{\stlabel}[2]{\node[anchor=south,inner sep=0pt,font=\footnotesize]
  at ([xshift=#1\linewidth,yshift=1.5pt]fig.north west) {#2};}
\begin{figure*}[!t]
    \centering
    \begin{tikzpicture}
        \node[inner sep=0pt,anchor=south west] (fig) at (0,0)
            {\includegraphics[width=\linewidth,trim=0 0 0 21,clip]{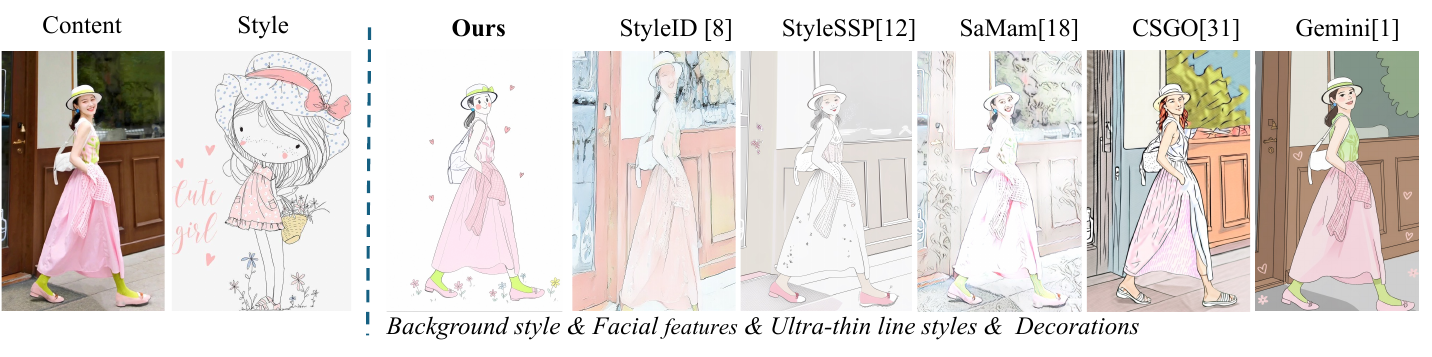}};
        \stlabel{0.0573}{Content}
        \stlabel{0.1839}{Style}
        \stlabel{0.3345}{\textbf{Ours}}
        \stlabel{0.4725}{StyleID~\cite{styleij}}
        \stlabel{0.5934}{StyleSSP~\cite{xu2025stylessp}}
        \stlabel{0.7123}{SaMam~\cite{liu2025samam}}
        \stlabel{0.8289}{CSGO~\cite{xing2025csgo}}
        \stlabel{0.9417}{Gemini~\cite{google2025geminiimage}}
    \end{tikzpicture}
    \vspace{-0.6em}
    \caption{Comparison with recent style-transfer methods and direct MLLM generation. This example stresses a clean background, simplified facial rendering, thin line art, and localized decorations. Baselines reproduce the palette while losing the reference's sparse line language or diffusing motifs indiscriminately; \sysname integrates these attributes while faithfully retaining the content subject and pose.}
    \label{fig:comp_recent}
\end{figure*}

\section{Introduction}
\label{sec:intro}

If every essence is a word, then each painting would be a poem breathing on canvas.
Grounded in Panofsky's iconology theory~\cite{IconographyandIconology} of visual art, style transfer is not merely ``painting'' content with palette or brushwork. Higher-level stylistic attributes span composition (e.g., geometric layout and negative space; Figs.~\ref{fig:teaser}(a,b)), narrative cues (expression, pose; Fig.~\ref{fig:teaser}(a)), mood and atmosphere (lighting, setting; Fig.~\ref{fig:teaser}(c)), and recurring motifs (ornamental elements; Figs.~\ref{fig:teaser}(e) and \ref{fig:comp_recent}).
Crucially, these attributes must be integrated in a \emph{content-aware manner}: prioritizing salient genre traits based on visual understanding and mapping features onto semantically corresponding regions to preserve overall harmony.

Existing arbitrary style transfer (AST) approaches~\cite{chen2021iest,stytr2,zhang2023InST,zhang2023ucast,styleij,styleshot,wang2024instantstyle,attentiondi,xing2025csgo,xu2025stylessp,liu2025samam} exhibit structural limitations when dealing with higher-level stylistic attributes. By mechanically disentangling style from content, they collapse semantic style into shallow color and texture, neglecting composition and ornamentation. Furthermore, their static, single-pass global operations indiscriminately propagate object-level features across unrelated regions (Fig.~\ref{fig:comp_recent}).
Recent multimodal large language models (MLLMs)~\cite{seedream2025seedream,google2025geminiimage,OpenAI2025GPT4oImage,Comanici2025Gemini2P} offer rich semantic understanding, yet a single direct invocation fails to manage the multi-faceted complexity of artistic style transfer without explicit planning (see Gemini in Fig.~\ref{fig:comp_recent}).

Inspired by the human creative process of ``composition--sketching--coloring--modeling--refining details--harmonization'', we rethink AST as a dynamic, iterative, perceptive workflow.
We introduce \sysname, a framework that operationalizes this human-like creative process via specialized MLLM collaboration.
\sysname comprises three core components:
(i) a \textbf{Task-Aware Rule Injection} module that derives declarative rule sets and constraints from user instructions;
(ii) an \textbf{Image-Aware Orchestrator} with a \textbf{Dynamic Multi-Agent Graph (DyMAG)} that synthesizes instance-tailored graph topologies, execution parameters, and critique specifications; and
(iii) a \textbf{Closed-Loop Multi-Agent System (MAS)} that executes the staged plan, performs structured self-critique, and dynamically expands revision stages to guarantee fidelity and visual harmony.

\noindent\textbf{Scope and Positioning: Re-synthesis vs.\ Warping.}
Classical AST manipulates feature statistics or attention maps over a \emph{fixed} content representation. This guarantees pixel-level geometric alignment, but inherently bounds stylization to surface texture. \sysname operates in a \emph{generative re-synthesis} regime: images are synthesized rather than warped, which enables transferring composition, motifs, and narrative cues. Consequently, content preservation is no longer an automatic byproduct, but must be \emph{declared and enforced}. We establish an explicit \emph{preservation contract} (Sec.~\ref{subsec:contract}) as a first-class object and success criteria. 
In summary, our main contributions are:
\begin{itemize}[leftmargin=*]
    \item \textbf{Contract-governed agentic framework (DyMAG).} We introduce \sysname, recasting style transfer from low-level feature warping to a goal-directed reasoning workflow. At its core, an instance-conditioned orchestrator dynamically compiles a multi-agent graph $\Phi$ and an explicit preservation contract $\mathcal{K}$, tailoring execution topology, node schemas, and auditable invariants to each unique image pair.
    \item \textbf{Model-agnostic plan representation and diagnostic reflection.} We demonstrate that \sysname's multi-stage plans serve as transferable intermediate representations capable of steering third-party diffusion backends (e.g., FLUX.1-Kontext) zero-shot. 
    \item \textbf{Decisive empirical superiority and efficiency scaling.} Across 13 baselines and an 89-artist user study (attaining 91.0\% overall preference), \sysname decisively conquers challenging artistic scenarios (composition, decorative motifs, atmospheric lighting) where existing baselines fail. Furthermore, test-time scaling over lightweight models outperforms expensive monolithic reasoning models at half the cost.
\end{itemize}

\section{Related Work}
\label{sec:related}

\begin{figure*}[!t]
    \centering
    \vspace{-0.5em}
    \includegraphics[width=\linewidth]{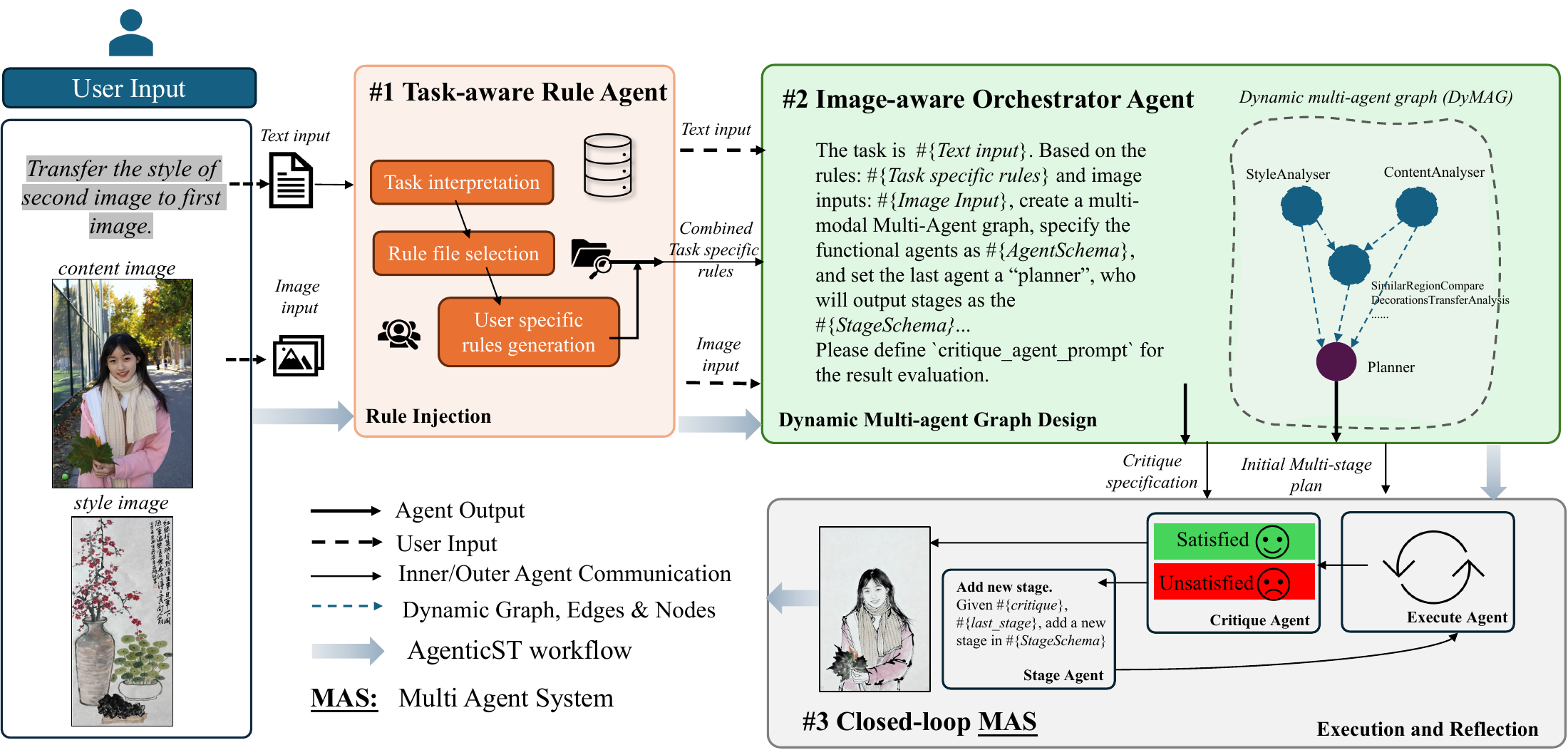}
    \vspace{-1.2em}
    \caption{Pipeline of \sysname. We begin with a Task-Aware Rule Injection Agent that derives declarative rules from text. The Orchestrator consumes the image bundle and rules to synthesize a Dynamic Multi-Agent Graph (DyMAG) and critique specification. DyMAG compiles into an actionable multi-stage plan, executed and refined via our Closed-Loop Multi-Agent System (MAS).}
    \label{fig:pipeline}
    \vspace{-0.5em}
\end{figure*}

\noindent\textbf{Arbitrary Image Style Transfer.}
Classical neural style transfer methods~\cite{huang2017adain,li2017wct,liu2021adaattn,An:2021:Artflow,chen2021iest,stytr2,zhang2023ucast} typically manipulate deep feature statistics or attention maps.
Diffusion-based approaches~\cite{cheng2023VCT,zhang2023InST,zstar,wang2024instantstyle,styleij,attentiondi,styleshot,xing2025csgo,xu2025stylessp,liu2025samam} achieve significantly higher visual fidelity and prompt alignment.
Recent representative works include CSGO~\cite{xing2025csgo}, which trains on curated triplets to disentangle content and style; SaMam~\cite{liu2025samam}, which leverages state-space Mamba blocks for near-linear global style attention; and StyleSSP~\cite{xu2025stylessp}, a training-free diffusion scheme that refines sampling initialization.
Yet, existing schemes remain static single-pass operations that collapse semantic style into shallow color/texture, struggling with composition and motifs, \sysname replaces shallow feature blending with multi-stage reasoning, progressively realizing composition, etc.

\noindent\textbf{Unified Multimodal Perception and Generation Models.}
Recent frontier MLLMs unite understanding and generative synthesis within single backbones~\cite{OpenAI2025GPT4oImage,seedream2025seedream,google2025geminiimage,Comanici2025Gemini2P}. Models such as GPT-4o~\cite{OpenAI2025GPT4oImage}, Doubao Seedream~4.0~\cite{seedream2025seedream}, and Gemini-2.5-flash-image~\cite{google2025geminiimage} natively generate images from conversational context.
Concurrently, autoregressive vision models explore style-aligned text-to-image synthesis (e.g., StyleAR~\cite{wu2025stylear}).
Yet, arbitrary style transfer remains non-trivial for raw MLLMs: single-pass prompting lacks multi-image grounding and diagnostic error correction, \sysname orchestrates lightweight MLLMs via instance-conditioned planning with professional skills and guidance.

\noindent\textbf{Multi-Agent Systems for Visual Creation.}
Multi-agent architectures decompose complex tasks into specialized collaborative roles with closed-loop verification~\cite{zhang-etal-2025-decoupled,Ma2025Talk2ImageAM,wang2024genartist,yang2024idea2img}.
For instance, Talk2Image~\cite{Ma2025Talk2ImageAM} and GenArtist~\cite{wang2024genartist} organize intention parsing and tool-use in iterative loops, while Idea2Img~\cite{yang2024idea2img} refines prompts by inspecting generated images.
\sysname diverges from these prior systems in three fundamental aspects:
\emph{(i) Structure}: Prior works commit to fixed agent roles or static dispatch routines; \sysname dynamically synthesizes both graph topology and node parameters per content--style pair.
\emph{(ii) Objective}: While prior agents optimize text instruction following, \sysname formulates aesthetic criteria via an instance-tailored critique specification $\mathcal{C}$ grounded in a formal preservation contract $\mathcal{K}$.
\emph{(iii) Reference Conditioning}: Prior systems operate predominantly on text instructions, whereas \sysname maintains continuous visual reference conditioning across multi-stage execution (Sec.~\ref{subsec:mas}).

\section{Method}
\label{sec:method}

\subsection{Overview}
\label{sec:overview}

\sysname reframes arbitrary style transfer from low-level feature warping into a goal-directed reasoning workflow (Fig.~\ref{fig:pipeline}).
Given content image $I_c$, style reference $I_s$, and optional text instruction $\tau$, execution proceeds across three coordinated modules:
First, a \textbf{Task-Aware Rule Agent} (Sec.~\ref{subsec:rule}) compiles $\tau$ against repository $\mathcal{F}_{\text{rules}}$ into declarative rule set $\mathcal{R}$.
Second, an \textbf{Image-Aware Orchestrator Agent} (Sec.~\ref{subsec:orch}) analyzes $(\mathcal{R}, I_c, I_s)$ to dynamically synthesize a pair-tailored Dynamic Multi-Agent Graph (DyMAG) $\Phi$ and critique specification $\mathcal{C}$, compiling into an executable multi-stage plan $\mathcal{P}=\langle S_1,\dots,S_K\rangle$.
Third, a \textbf{Closed-Loop MAS} (Sec.~\ref{subsec:mas}) executes $\mathcal{P}$ via Execute Agent $A_E$, evaluates intermediate drafts against $\mathcal{C}$ with Critique Agent $A_C$, and dynamically expands corrective stages via Stage Agent $A_S$.
By replacing lossy text-prompt rewriting with dual-channel visual grounding, our system architecture enforces an explicit preservation contract $\mathcal{K}$ (Sec.~\ref{subsec:contract}) while directly routing reference pixels to generation stages. All notations are cataloged in Supplementary Table~S1.

\subsection{Task Definition and the Preservation Contract}
\label{subsec:contract}

A fundamental ambiguity in arbitrary style transfer lies in formalizing preservation: when an artistic style radically re-renders a scene (e.g., ink-wash abstraction or impasto), visual divergence alone cannot determine correctness—it is faithful stylization if intended, but semantic degradation if unconstrained. To resolve this, \sysname formalizes preservation as an explicit, verifiable output rather than heuristic prompt trial-and-error. Prior to generation, analysis derives a \textbf{Preservation Contract} $\mathcal{K}$:
\begin{equation}
\setlength{\abovedisplayskip}{3pt}
\setlength{\belowdisplayskip}{3pt}
\mathcal{K} = \{(g_j,\; \mathrm{keep}_j,\; \mathrm{change}_j)\}_{j=1}^{M},
\label{eq:contract}
\end{equation}
where $g_j$ denotes a semantic region (e.g., face, hair, background), $\mathrm{keep}_j$ specifies invariant attributes, and $\mathrm{change}_j$ enumerates attributes targeted for transformation. Attributes span four classes:
(1) \emph{identity-critical} (facial skeletal proportions, recognizability);
(2) \emph{structure-critical} (pose, spatial geometry, object count);
(3) \emph{style-transferable} (color palette, brushwork, linework, ornamentation, mood, and expression when permitted); and
(4) \emph{user-controlled} (attributes dynamically reassigned by $\tau$).

The contract serves three essential system functions:
(i) it conditions the executor by injecting $\mathrm{keep}_j$ as explicit hard constraints into stage prompts;
(ii) it parameterizes the critique specification $\mathcal{C}$, ensuring reflection evaluates against pre-declared goals rather than post-hoc impressions; and
(iii) it renders evaluation verifiable: visual variation constitutes \emph{transfer} only if declared in $\mathrm{change}_j$ and moving toward $I_s$, and \emph{drift} otherwise (Sec.~\ref{sec:com-quan}).
Under the default preservation policy, core subject identity, anatomical geometry, and spatial layout reside in $\mathrm{keep}_j$, while artistic rendering, brushwork, and ornamentation reside in $\mathrm{change}_j$ (user-customized policy overrides are detailed in Supplementary Table~\ref{tab:user_settings}).

\subsection{Task-Aware Rule Injection}
\label{subsec:rule}

To achieve domain expertise without model fine-tuning, the \textbf{Rule Injection Agent} parses textual guidance $\tau$ against a repository of modular rule files $\mathcal{F}_{\text{rules}}$. Each rule file encapsulates:
(i) \emph{task schema} (I/O contracts, admissible/forbidden operation domains);
(ii) \emph{criteria \& constraints} (preservation invariances, aesthetic thresholds); and
(iii) \emph{priorities \& guards} (compositional hierarchy, safety/identity protection).
Formally, the compiled rule set $\mathcal{R}$ is formulated as:
\begin{equation}
\setlength{\abovedisplayskip}{3pt}
\setlength{\belowdisplayskip}{3pt}
\mathcal{R} = A_{\text{rule}}(\mathcal{F}_{\text{rules}}, \tau) = \mathcal{R}_{\text{file}} \cup \mathcal{R}_{\text{user}},
\label{eq:rule}
\end{equation}
where $\mathcal{R}_{\text{file}}$ provides baseline constraints and $\mathcal{R}_{\text{user}}$ incorporates user-specified directives. Decoupling task logic from model weights makes agent behavior transparent and pluggable, facilitating seamless expansion to related vision tasks (Sec.~\ref{sec:exp-effect}).

\subsection{Image-Aware Orchestrator and DyMAG}
\label{subsec:orch}

\begin{figure}[t]
    \centering
    \includegraphics[width=\linewidth]{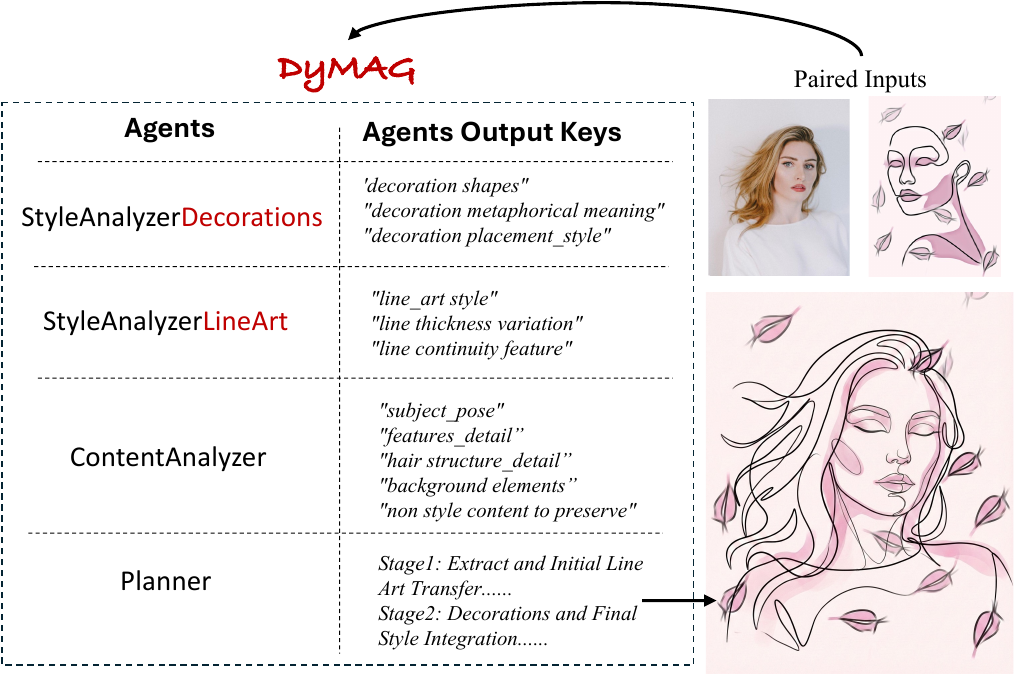}
    \vspace{-1.5em}
    \caption{A typical DyMAG instance. The orchestrator synthesizes analyzers matching reference attributes (e.g., motif and line art). The \texttt{ContentAnalyzer} outputs the preservation contract $\mathcal{K}$ (Sec.~\ref{subsec:contract}), passing explicit constraints to the executor and critic. Textual prompts steer sub-symbolic pixel processing without replacing image references.}
    \label{fig:dymag}
\end{figure}

Because artistic styles diverge in visual priorities (e.g., fine brushstrokes vs. flat decorative motifs), static workflows cannot generalize across arbitrary inputs.
Unlike prior agent pipelines relying on fixed agent roles, our key technical contribution is \textbf{Instance-Conditioned Graph Compilation}: the \textbf{Orchestrator Agent} $A_{\mathrm{Orch}}$ ingests $(\mathcal{R}, \mathcal{I})$ and dynamically synthesizes a Dynamic Multi-Agent Graph (DyMAG) $\Phi=(V,E)$ along with a tailored critique specification $\mathcal{C}$.
Each node $\phi_i \in V$ is parameterized by an \emph{AgentSchema} $\Sigma_i = (T_i, P_i, I_i)$, specifying its generation temperature $T_i$, specialized prompt $P_i$, and input dependencies $I_i$. Directed edges $(\phi_j \to \phi_i) \in E$ establish information flow. Formally:
\begin{align}
\setlength{\abovedisplayskip}{2pt}
\setlength{\belowdisplayskip}{2pt}
\mathcal{C},\, \{\Sigma_i\}_{\phi_i\in V} &= A_{\mathrm{Orch}}(\mathcal{R}, \mathcal{I}), \label{eq:crit}\\
\Phi &= \operatorname{InstantiateDyMAG}\!\big(\{\Sigma_i\}_{\phi_i\in V}\big), \label{eq:inst}\\
\mathcal{P} &= \operatorname{Aggregate}\!\big(\{\phi_i(\operatorname{inputs}(I_i) \mid P_i, T_i)\}\big). \label{eq:plan_compact}
\end{align}
The compiled plan $\mathcal{P} = \langle S_1,\dots, S_K\rangle$ schedules sequential operations (e.g., structural sketch extraction, region-adaptive stylization, motif synthesis, and tonal harmonization).
As illustrated in Fig.~\ref{fig:dymag}, $A_{\mathrm{Orch}}$ customizes across three axes:
(1) \emph{graph topology} (instantiating specialized analyzers such as motif detectors only when relevant);
(2) \emph{node parameters} (tuning temperature and prompts to balance creativity and semantic adherence); and
(3) \emph{critique specifications} (combining preservation contracts $\mathcal{K}$ with genre-specific criteria). We systematically validate the architectural necessity of instance-conditioned compilation over static graph baselines in Sec.~\ref{sec:ablation} and show its effectiveness.

\subsection{Closed-Loop Multi-Agent System}
\label{subsec:mas}

The plan $\mathcal{P}$ and critique specification $\mathcal{C}$ are executed by our closed-loop MAS across three interacting agents.
The \textbf{Execute Agent} $A_E$ drives a native multimodal generator (e.g., Gemini-2.5-flash-image or qwen-image-edit-2511), processing interleaved image-text sequences to progressively generate refined drafts from $S_1$ to $S_K$.

\noindent\textbf{Text as Control Signal, not Style Carrier.}
Crucially, raw pixels of $I_c$ and $I_s$ are directly passed alongside textual instructions. Language serves as a discrete control signal over continuous visual evidence, directing \emph{where} and \emph{how} sub-symbolic textures, brushwork, and motifs should be applied while preserving declared invariants. The orchestrator selectively routes reference pixels $I_s$ to relevant generation stages, preventing visual clutter while ensuring direct grounding when synthesizing localized artistic motifs.

\noindent\textbf{Diagnostic Reflection and Dynamic Stage Expansion.}
The \textbf{Critique Agent} $A_C$ evaluates candidate drafts against pre-declared specification $\mathcal{C}$. If satisfaction criteria are met, the output is accepted. Otherwise, rather than blindly mutating prompts (which causes semantic drift in generic self-refinement), our key design is \textbf{Stateful Stage Expansion}: the \textbf{Stage Agent} $A_S$ formulates an additional corrective operation $S_{r+K}$ grounded in $A_C$'s diagnostic feedback, where $r$ denotes the reflection iteration index. Capped at $R_{\max}=3$, this closed loop converges in 1.56 iterations on average, correcting localized inconsistencies and securing artistic harmony.

\begin{figure*}[t]
    \centering
    \hspace{-1em}
    \includegraphics[width=\linewidth]{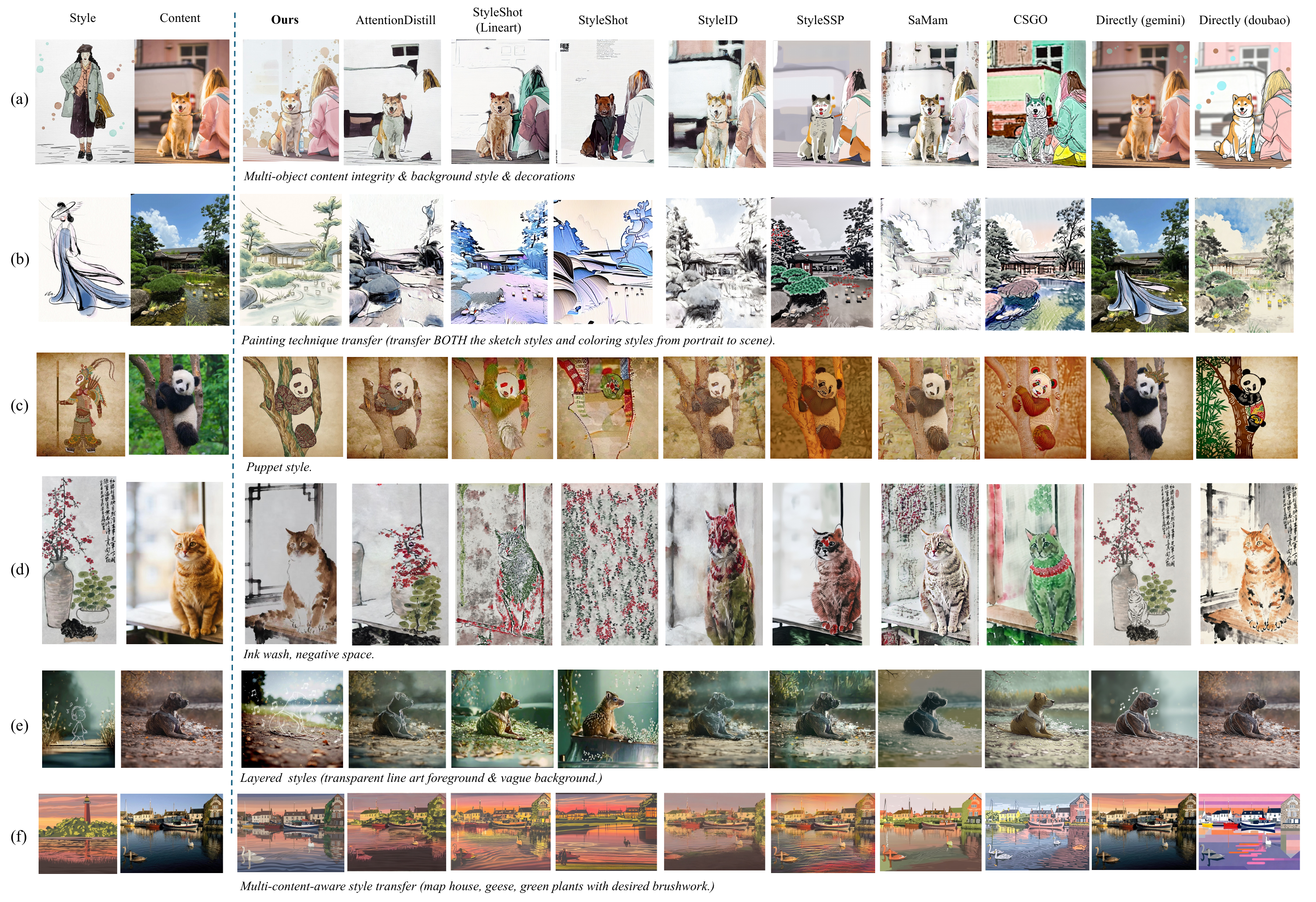}
    \vspace{-1.5em}
    \caption{Qualitative comparisons with state-of-the-art arbitrary style transfer methods and direct generation by contemporary MLLMs across diverse artistic domains: composition-centric layouts, fine-grained decorative motifs, brushwork typologies, and abstract portrait aesthetics. Baseline approaches frequently either fail to transfer stylistic nuances or disrupt content structures, while \sysname consistently produces harmonious, content-aware, and faithful stylizations.}
    \label{fig:com}
    \vspace{-0.5em}
\end{figure*}

\section{Experiments}
\label{sec:experiments}

\subsection{Implementation Details}
\label{sec:exp-setup}

\noindent\textbf{Model Backbones.}
We instantiate \sysname using modern MLLMs. Multimodal understanding relies on \textit{gemini-2.5-flash}~\cite{Comanici2025Gemini2P} as a lightweight reasoning backbone; multimodal generation defaults to \textit{gemini-2.5-flash-image}~\cite{google2025geminiimage} and \textit{doubao-seedream-4.0}~\cite{seedream2025seedream}. To demonstrate backbone independence, we also evaluate open-weight understanding model Qwen3-VL~\cite{qwen3-vl} and generator \textit{qwen-image-edit-2511}~\cite{qwenedit} (Supplementary Fig.~\ref{fig:qwen}).

\noindent\textbf{Baselines.}
We benchmark against 11 published style-transfer methods: CNN-based (UCAST~\cite{zhang2023ucast}), Transformer-based (StyTr$^2$~\cite{stytr2}), Inversion-based (InST~\cite{zhang2023InST}), Mamba-based (SaMam~\cite{liu2025samam}), and Diffusion-based (CSGO~\cite{xing2025csgo}, StyleShot~\cite{styleshot}, StyleSSP~\cite{xu2025stylessp}, StyleID~\cite{styleij}, AttentionDistill~\cite{attentiondi}, Z$^*$~\cite{zstar}).
We also compare direct single-pass outputs of \textbf{Gemini (Flash)}~\cite{google2025geminiimage}, \textbf{Doubao}~\cite{seedream2025seedream}, and \textbf{Gemini Pro (with thinking)}~\cite{google2025proimage}.
To isolate orchestration from backbone quality, we construct four controlled agentic baselines driving the \emph{identical} generator: (1) \emph{Direct, strong prompt} (enumerating composition, palette, and motifs); (2) \emph{Single-agent CoT} (analyze-then-generate in one pass); (3) \emph{Generic self-refinement} (fixed 3-round critique loop); and (4) \emph{Idea2Img}~\cite{yang2024idea2img} (general-purpose prompt refinement; detailed in Supplementary Sec.~\ref{sec:supp-idea2img}).

\noindent\textbf{Evaluation Suites.}
Following StyleID~\cite{styleij}, we evaluate on: (i) 20 style images from \textit{WikiArt}~\cite{Tan2017ImprovedAF} and 20 content images from MS COCO~\cite{Lin2014MicrosoftCC} (400 pairs); and (ii) 20 portrait images against 20 complex styles stress-testing composition, dense motifs, and brushwork (400 pairs), yielding 800 evaluations per baseline. All evaluation suites, manifests, and implementation code will be made publicly available.

\subsection{Qualitative Comparisons}
\label{sec:com-qual}

Qualitative comparisons across diverse artistic genres are showcased in Fig.~\ref{fig:com} (extended in Supplementary Fig.~\ref{fig:sup-com}).
Feature-statistics and attention-manipulation baselines exhibit characteristic failure modes: AttentionDistill~\cite{attentiondi} copies localized style fragments onto arbitrary regions; StyleShot~\cite{styleshot} exhibits unstable texture bleeding; StyleID~\cite{styleij} compromises fine facial structures; StyleSSP~\cite{xu2025stylessp} over-smooths, diluting target brushwork; and CSGO~\cite{xing2025csgo} and SaMam~\cite{liu2025samam} frequently confuse foreground subjects with background elements.
Direct single-pass MLLM generations (Gemini, Doubao) fail to synthesize composite stylistic layers, yielding generic, under-stylized results.
In contrast, \sysname consistently produces visually compelling artworks that seamlessly merge high-level composition and ornamental motifs while strictly honoring content semantics.

\subsection{Quantitative Evaluation}
\label{sec:com-quan}

\noindent\textbf{Traditional Quantitative Benchmarks.}
Following standard arbitrary style transfer protocols~\cite{styleij,xing2025csgo,xu2025stylessp,liu2025samam}, we evaluate content preservation via CLIP-I~\cite{radford2021learning} and LPIPS~\cite{Zhang2018TheUE}, style similarity via CSD~\cite{csd} and FID~\cite{Heusel2017GANsTB}, and joint perceptual stylization quality via ArtFID~\cite{Wright2022ArtFIDQE}.
As reported in Table~\ref{tab:com}, \sysname decisively outperforms all 13 comparison baselines across all five classical metrics, surpassing both specialized diffusion models (e.g., CSGO, StyleSSP) and direct MLLM generations.

\begin{table*}[t]
\setlength{\abovecaptionskip}{3pt}
\setlength{\belowcaptionskip}{4pt}
  \centering
  \caption{Quantitative comparison of arbitrary style transfer methods on traditional content preservation (LPIPS, CLIP-I) and style similarity (CSD, ArtFID, FID) metrics. Best results are shown in \textbf{bold}.}
  \label{tab:com}
  \small
  \resizebox{\textwidth}{!}{
    \begin{tabular}{l|cccccccccccc|cc}
      \toprule
      \textbf{Metrics} &
      \textbf{Ours} &
      \begin{tabular}{@{}c@{}}StyTr$^2$\\~\cite{stytr2}\end{tabular}& \begin{tabular}{@{}c@{}}InST\\ ~\cite{zhang2023InST}\end{tabular}& \begin{tabular}{@{}c@{}}UCAST\\ ~\cite{zhang2023ucast}\end{tabular}& \begin{tabular}{@{}c@{}}Z$^*$\\ ~\cite{zstar}\end{tabular}& \begin{tabular}{@{}c@{}}StyleID\\ ~\cite{styleij}\end{tabular}& \begin{tabular}{@{}c@{}}StyleShot\\~\cite{styleshot}\end{tabular} &
      \begin{tabular}{@{}c@{}}StyleShot\\lineart~\cite{styleshot}\end{tabular} &
      \begin{tabular}{@{}c@{}}Attention\\Distill~\cite{attentiondi}\end{tabular} &
      \begin{tabular}{@{}c@{}}StyleSSP\\~\cite{xu2025stylessp}\end{tabular} & \begin{tabular}{@{}c@{}}SaMam\\~\cite{liu2025samam}\end{tabular} & \begin{tabular}{@{}c@{}}CSGO\\~\cite{xing2025csgo}\end{tabular} & \begin{tabular}{@{}c@{}}Doubao\\~\cite{seedream2025seedream}\end{tabular} & \begin{tabular}{@{}c@{}}Gemini (Flash)\\~\cite{google2025geminiimage}\end{tabular} \\
      \midrule
      LPIPS~\cite{Zhang2018TheUE} $\downarrow$ &
      \textbf{0.4806} & 0.6536 & 0.7457 & 0.6566 & 0.6128 & 0.6369 & 0.7349 & 0.5864 & 0.5403 & 0.5032 & 0.5493 & 0.5946 & 0.5337 & 0.5421 \\
      CLIP-I~\cite{radford2021learning} $\uparrow$ &
      \textbf{0.5622} & 0.4021 & 0.4967 & 0.4727 & 0.5372 & 0.5479 & 0.4879 & 0.5294 & 0.5087 & 0.5485 & 0.5486 & 0.5496 & 0.5124 & 0.5355 \\ \midrule[0.1pt]
      CSD-score~\cite{csd} $\uparrow$ &
      \textbf{0.4871} & 0.3573 & 0.1622 & 0.3719 & 0.2896 & 0.4403 & 0.4408 & 0.4263 & 0.4799 & 0.4052 & 0.3140 & 0.4039 & 0.2396 & 0.2145 \\ \midrule[0.1pt]
       ArtFID~\cite{Wright2022ArtFIDQE} $\downarrow$ &
      \textbf{41.033} & 44.720 & 62.142 & 55.633 & 44.406 & 49.212 & 48.848 & 45.855 & 44.150 & 43.255 & 46.225 & 
      42.287 & 45.177 & 45.011 \\
      FID~\cite{Heusel2017GANsTB} $\downarrow$ &
      \textbf{23.805} & 26.089 & 34.462 & 32.619 & 29.105 & 29.070 & 27.074 & 28.021 & 27.018 & 27.817 & 28.923 & 25.597 & 31.675 & 31.917 \\
      \bottomrule
    \end{tabular}
  }
\end{table*}

\begin{table*}[t]
\setlength{\abovecaptionskip}{2pt}
\setlength{\belowcaptionskip}{2pt}
\centering
\caption{Backbone-controlled orchestration comparison: every method drives the identical generation backend (\texttt{gemini-2.5-flash-image}). Preservation is evaluated on the 50 non-silhouette pairs. Content framing denotes the percentage of outputs preserving content aspect ratio.}
\label{tab:agentic}
\small
\resizebox{0.88\linewidth}{!}{
\begin{tabular}{l|l|c|cc|cc|c}
\toprule
& & & \multicolumn{2}{c|}{\textbf{Style fidelity}} & \multicolumn{2}{c|}{\textbf{Preservation}} & \\
\textbf{Method} & \textbf{Orchestration} & \textbf{Stages} & \textbf{BT}$\uparrow$ & \textbf{Win}$\uparrow$ & \textbf{LMD}$\downarrow$ & \textbf{Gaze}$\downarrow$ & \textbf{Framing}$\uparrow$ \\
\midrule
Direct, minimal prompt & single pass & 1 & 0.65 & 41\% & 0.029 & 0.028 & 0\% \\
Direct, strong prompt  & single pass & 1 & 0.53 & 35\% & \textbf{0.029} & 0.021 & 2\% \\
Single-agent CoT       & analyze-then-generate & 1 & 1.21 & 59\% & 0.035 & 0.026 & 5\% \\
Generic self-refinement& fixed critique loop   & 3 & 0.71 & 44\% & 0.058 & 0.118 & 0\% \\
\textbf{\sysname (ours)} & instance-conditioned graph & 2--6 & \textbf{1.89} & \textbf{71\%} & 0.037 & \textbf{0.021} & \textbf{30\%} \\
\midrule
\multicolumn{8}{l}{\emph{General-purpose agentic baseline (evaluated on 8-pair subset; see text)}} \\
Idea2Img~\cite{yang2024idea2img} & prompt self-refinement & 3 rounds & 0.03 & 4\% & 0.065 & 0.011 & 0\% \\
\bottomrule
\end{tabular}}
\vspace{-0.5em}
\end{table*}


\begin{table}[t]
\setlength{\abovecaptionskip}{2pt}
\setlength{\belowcaptionskip}{2pt}
\centering
\caption{Style fidelity by forced pairwise judging over 60 pairs (10 portraits $\times$ 6 styles, 1500 judgements, order-swap agreement 83\%). BT: Bradley--Terry strength. Restricted cut drops 20 pairs with mismatched framing.}
\label{tab:style_ab}
\small
\resizebox{\columnwidth}{!}{
\begin{tabular}{lcc@{\hskip 8pt}cc}
\toprule
& \multicolumn{2}{c}{\textbf{All 60 pairs}} & \multicolumn{2}{c}{\textbf{Restricted, 40 pairs}} \\
\cmidrule(r){2-3}\cmidrule(l){4-5}
\textbf{Method} & \textbf{BT} $\uparrow$ & \textbf{Win rate} & \textbf{BT} $\uparrow$ & \textbf{Win rate} \\
\midrule
\textbf{\sysname}       & \textbf{1.89} & \textbf{71\%} & \textbf{2.12} & \textbf{75\%} \\
Single-agent CoT        & 1.21 & 59\% & 1.16 & 59\% \\
Generic self-refinement & 0.71 & 44\% & 0.67 & 43\% \\
Direct, minimal prompt  & 0.65 & 41\% & 0.57 & 38\% \\
Direct, strong prompt   & 0.53 & 35\% & 0.48 & 34\% \\
\bottomrule
\end{tabular}}
\vspace{-0.5em}
\end{table}

\paragraph{MLLM Assessment.}
To avoid benchmark bias, we further evaluate all baselines using ArtiMuse~\cite{cao2025_artimuse}, a specialized aesthetics assessment model trained on 10,000 expert-curated artworks (Supplementary Table~\ref{tab:artmuse_main}, diagnostic cases in Fig.~\ref{fig:sup-artmuse}). \sysname achieves decisive gains across all five criteria, exceeding prior methods by $+6.23$ on style faithfulness (over AttentionDistill) and $+4.02$ on content preservation over Doubao ($+5.43$ over Gemini, $+8.74$ over specialized AST baselines).

\paragraph{User Study}
We conducted a subjective user study to evaluate perceived style transfer quality. To evaluate stylistic results with expert sensitivity, we invited participants with art backgrounds to compare our method with  \textbf{CSGO}~\cite{xing2025csgo}, \textbf{StyleSSP}~\cite{xu2025stylessp}, and  \textbf{direct stylization of Gemini}~\cite{google2025geminiimage}. For each test case, participants were shown four anonymized candidates (denoted as Fig.~(1)--(4)) and asked to provide single-choice judgments on three criteria: (i) \textit{most faithful brushwork/texture}; (ii) \textit{best preservation of salient stylistic traits}; and (iii) \textit{best overall style transfer}. The questionnaire contained 10 independent cases (each case with four images). To mitigate positional bias, the display order of the four candidates was randomized across participants. 
We summarize outcomes as \textbf{vote proportions (\%)} for each model under each criterion, aggregated over all cases and participants. A total of 43 valid responses were collected. As presented in Table \ref{tab:user_study}, our results are preferred by the majority of participants across all criteria.

\begin{table}[t]
\setlength{\abovecaptionskip}{3pt}
\setlength{\belowcaptionskip}{6pt}
\centering
\caption{User study proportions (\%) for each criterion and model. The \textbf{best} are shown in bold.}
\label{tab:user_study}
\scalebox{0.65}{
\begin{tabular}{lrrrr}
\toprule
Criterion & Ours & CSGO~\cite{xing2025csgo} & StyleSSP~\cite{xu2025stylessp} & Gemini (Flash)~\cite{google2025geminiimage} \\
\midrule
Brushwork/Texture (\%) & \textbf{78.6} & 2.33 & 5.35 & 13.72 \\
Salient Stylistic Traits (\%) & \textbf{93.26} & 1.86 & 0.93 & 3.95 \\
Overall Style Transfer (\%) & \textbf{92.09} & 3.26 & 0.7 & 3.95 \\
\bottomrule
\end{tabular}}
\vspace{-0.5em}
\end{table}

\paragraph{Fine-Grained Geometric Preservation.}
We evaluate structural integrity directly using normalized facial landmark drift (LMD) and gaze deviation.
As reported in Table~\ref{tab:agentic}, \sysname achieves exceptional structural adherence (LMD of $0.037$, gaze drift of $0.021$), on par with conservative single-pass generation. This demonstrates that \sysname synthesizes bold artistic styles without compromising underlying facial and anatomical geometry.

\paragraph{Pairwise Style Fidelity.}
Table~\ref{tab:style_ab} reports pairwise comparisons across 60 portrait--style pairs (1,500 judgments). \sysname attains a decisive 71\% win rate ($p<0.0001$). Under a controlled cut where all evaluated methods produce matched framing, our win rate rises to 75\% ($p<0.0001$). Dimensional breakdown (Supplementary Table~\ref{tab:style_by_dim}) confirms consistent superiority across diverse artistic genres.

\subsection{Isolating the Agentic Design}
\label{sec:agentic-isolation}

\begin{figure}[t]
    \centering
    \includegraphics[width=\linewidth]{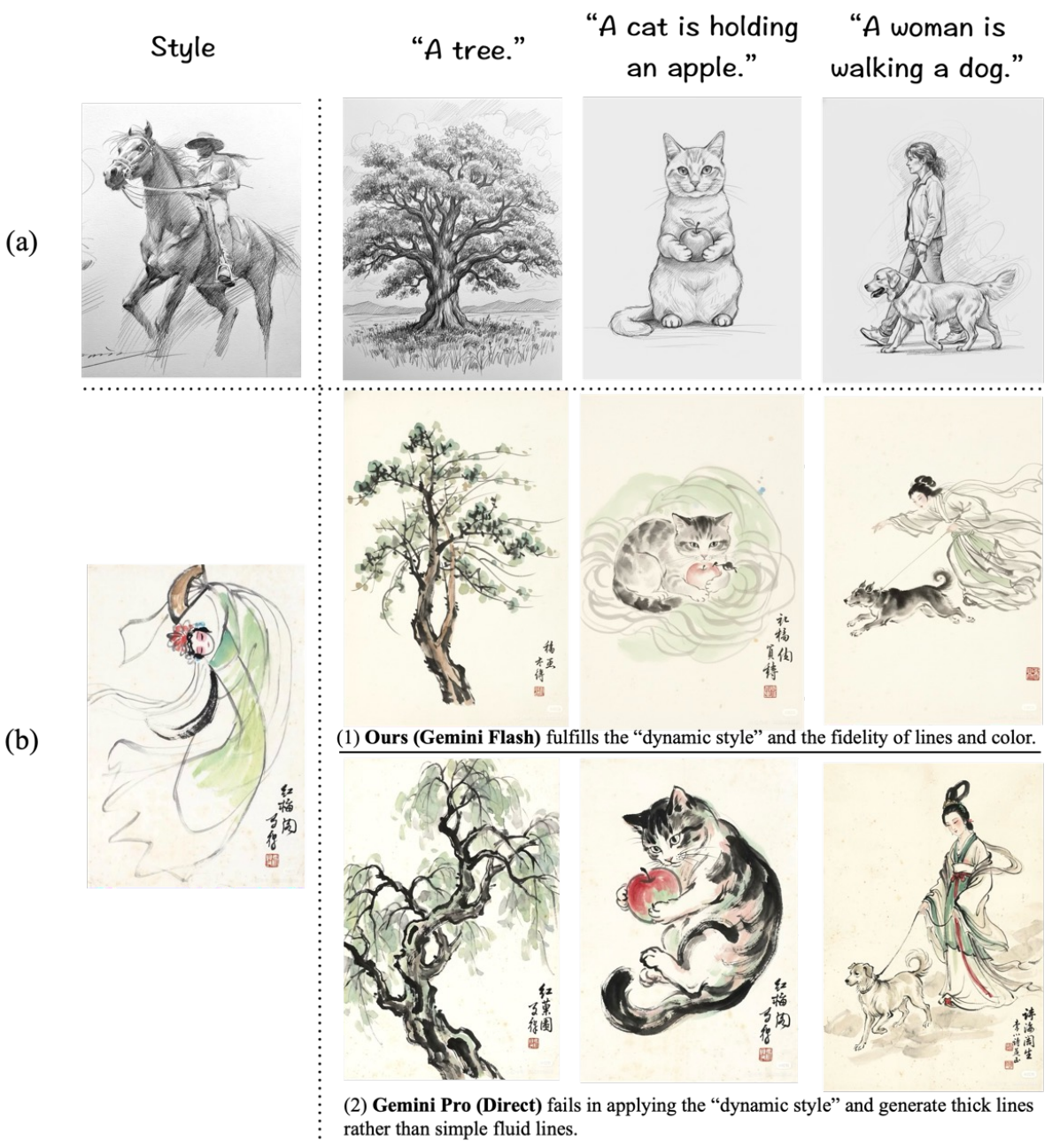}
    \vspace{-1em}
    \caption{Extension to text-guided stylized generation via declarative rule injection ($\mathcal{F}_{\text{TS}}$), preserving fine style attributes while realizing text-specified content.}
    \label{fig:t2i}
    \vspace{-0.5em}
\end{figure}

\begin{figure}[t]
    \centering
    \includegraphics[width=\linewidth]{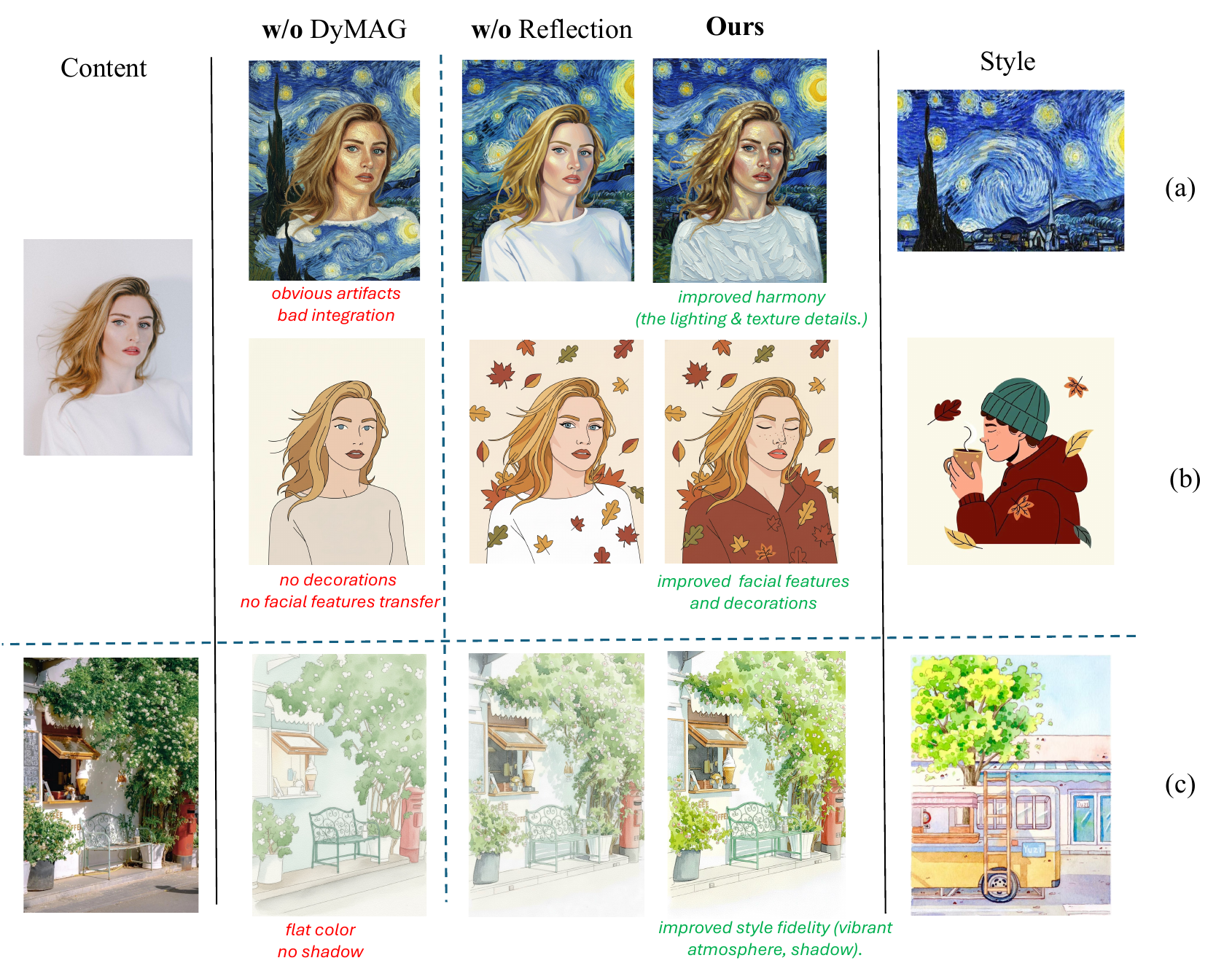}
    \vspace{-0.6em}
    \caption{Qualitative ablation of DyMAG and closed-loop reflection. Disabling DyMAG (static graph baseline) causes structural mismatches, missing motifs, and disconnected lighting. Disabling reflection yields coarse drafts lacking textural depth. \sysname achieves balanced, high-fidelity stylization with superior content--style harmony.}
    \label{fig:abla}
    \vspace{-0.5em}
\end{figure}

\paragraph{Backbone-Controlled Orchestration.}
Table~\ref{tab:agentic} isolates orchestration quality from backend model capabilities by driving the identical generator (\texttt{gemini-2.5-flash-image}).
Single-pass strong prompting attains only a 35\% win rate, and generic self-refinement reaches 44\% (while degrading gaze drift to 0.118). In contrast, \sysname achieves a 71\% win rate alongside sharp geometric preservation. General-purpose agentic Idea2Img~\cite{yang2024idea2img} attains a 4\% win rate due to unconstrained prompt rewrites that cause severe semantic drift away from the content reference, highlighting the critical role of domain-specific graph topology and preservation contracts.


\begin{table}[t]
\setlength{\abovecaptionskip}{2pt}
\setlength{\belowcaptionskip}{2pt}
\centering
\caption{Model-agnostic plan replay on FLUX.1-Kontext (open-weight diffusion). Forced pairwise judging over 8 pairs (264 judgements, order-swap agreement 88\%). $p$ denotes two-sided sign test.}
\label{tab:plan_transfer}
\small
\resizebox{\columnwidth}{!}{
\begin{tabular}{lccc}
\toprule
\textbf{Arm} & \textbf{BT} $\uparrow$ & \textbf{Win rate} & \textbf{vs.\ named floor} \\
\midrule
Named style, one call (floor)    & 0.31 & 19\% & -- \\
Our plan, flattened to one call  & \textbf{1.34} & \textbf{66\%} & 5--1--2 \ ($p=0.22$) \\
Our plan, executed in stages     & \textbf{1.34} & \textbf{66\%} &\textbf{ 7--1--0} \ ($p=0.07$) \\
\bottomrule
\end{tabular}}
\vspace{-0.5em}
\end{table}

\paragraph{Model-Agnostic Utility of the Plan.}
To test whether \sysname's plans generalize across disparate architectures, we replay them on \texttt{FLUX.1-Kontext}, an open-weight diffusion model that never observes our agent prompts or the style image (Table~\ref{tab:plan_transfer}; visual transfer in Supplementary Fig.~\ref{fig:plan_transfer} of another open source model). Both plan-carrying arms attain a 66\% win rate against the baseline floor, with staged execution showing a strong trend ($p=0.07$, 7--1--0) despite compact sample size. This confirms that the plan functions as a model-agnostic visual intermediate representation.

\subsection{Extensibility and Efficiency}
\label{sec:exp-effect}

\paragraph{Framework Extensibility.}
Injecting declarative rule files extends \sysname without code modification:
(a) \emph{Text-guided stylization}: injecting rule file $\mathcal{F}_{\text{TS}}$ synthesizes novel text-prompted subjects imbued with reference style attributes (Fig.~\ref{fig:t2i});
(b) \emph{IP-creation}: injecting $\mathcal{F}_{\text{IP}}$ transfers character design language across diverse novel identities (Supplementary Figs.~\ref{fig:ip},~\ref{fig:sup-ip}).

\begin{table}[t]
\setlength{\abovecaptionskip}{2pt}
\setlength{\belowcaptionskip}{2pt}
\centering
\caption{Efficiency comparison against Gemini Pro with thinking~\cite{google2025proimage}. Test-time scaling over lightweight models yields higher fidelity at half the cost.}
\label{tab:efficiency}
\small
\resizebox{\columnwidth}{!}{
\begin{tabular}{l|cc|ccccc}
\toprule
\textbf{Method} & \textbf{Time(s)}$\downarrow$ & \textbf{Cost}$\downarrow$ & \textbf{ArtFID}$\downarrow$ & \textbf{FID}$\downarrow$ & \textbf{LPIPS}$\downarrow$ & \textbf{CLIP-I}$\uparrow$ & \textbf{CSD}$\uparrow$ \\
\midrule
Gemini Pro      & 42 & \$0.244 & 43.68 & 26.10 & 0.5108 & 0.5362 & 0.4753 \\
\textbf{\sysname} & \textbf{40} & \textbf{\$0.129} & \textbf{41.03} & \textbf{23.81} & \textbf{0.4806} & \textbf{0.5622} & \textbf{0.4871} \\
\bottomrule
\end{tabular}}
\vspace{-0.5em}
\end{table}
\vspace{-1em}
\paragraph{Inference-Time Scaling and Cost-Effectiveness.}
As shown in Table~\ref{tab:efficiency}, bounded DyMAG planning (3 stages) and reflection ($R_{\max}=3$) consume $\approx$9k tokens, costing \$0.129 per task. A single call to Gemini Pro with thinking costs \$0.244 yet underperforms in artistic fidelity (Supplementary Fig.~\ref{fig:pro-flash}). Scaling test-time compute via lightweight multi-agent orchestration is thus substantially more cost-effective than querying heavyweight monolithic models.
\section{Ablation Studies}
\label{sec:ablation}

\sysname integrates three key innovations: (1) \emph{Dynamic Multi-Agent Graph (DyMAG)} for instance-tailored orchestration; (2) \emph{Closed-Loop Reflection} for iterative diagnostic refinement; and (3) \emph{Task-Aware Rule Injection} for extensible task adaptation (Sec.~\ref{sec:exp-effect}). Here we systematically isolate the contributions of DyMAG and reflection (Table~\ref{tab:abla}, Fig.~\ref{fig:abla}).

\begin{table}[t]
\setlength{\abovecaptionskip}{2pt}
\setlength{\belowcaptionskip}{2pt}
\caption{Ablation evaluating DyMAG and reflection loop across automatic metrics and user preference ratings (\%). Best in \textbf{bold}.}
\label{tab:abla}
\centering
\small
\resizebox{\columnwidth}{!}{
\begin{tabular}{l|ccc|cccc}
\toprule
\multirow{2}{*}{\textbf{Configuration}} & \multicolumn{3}{c|}{\textbf{Automatic Metrics}} & \multicolumn{4}{c}{\textbf{User Preference (\%)} $\uparrow$} \\
\cmidrule(lr){2-4} \cmidrule(lr){5-8}
 & ArtFID $\downarrow$ & FID $\downarrow$ & LPIPS $\downarrow$ & Content & Style & Visual & Overall \\
\midrule
w/o DyMAG      & 45.62 & 27.81 & 0.587 & 21.7 & 12.5 & 11.7 & 4.1 \\
w/o Reflection & 43.38 & 25.39 & 0.663 & 24.4 & 30.0 & 6.2  & 7.2 \\
\textbf{\sysname (Full)} & \textbf{41.03} & \textbf{23.81} & \textbf{0.481} & \textbf{54.0} & \textbf{57.5} & \textbf{82.1} & \textbf{88.7} \\
\bottomrule
\end{tabular}}
\vspace{-1em}
\end{table}
\vspace{-1em}
\paragraph{Effect of DyMAG.}
DyMAG introduces dynamism across two complementary dimensions: graph topology (conditional node instantiation) and node parameters (generation temperature and system prompts).
To isolate this, we construct a \textbf{Static ST-Agent} implementing a fixed critique spec $\mathcal{C}_{\text{static}}$, frozen 3-node graph $\Phi_{\text{static}}=\{\phi_s,\phi_t,\phi_p\}$ (style analyzer, detail analyzer, planner), and static parameters $\{(T_k,P_k,I_k)\}_{k\in\{s,t,p\}}$.
As shown in Fig.~\ref{fig:abla}, removing DyMAG severely impairs style fidelity and structural integration: (i) lighting and background textures dissociate from the subject (e.g., disjointed swirls in \textit{Starry Night}, Fig.~\ref{fig:abla}(a)); (ii) fine-grained motifs vanish (e.g., missing autumn foliage, Fig.~\ref{fig:abla}(b)); and (iii) tonal depth collapses into flat colors without cast shadows (Fig.~\ref{fig:abla}(c)).
These failures affirm that pair-specific orchestration across topology and prompts is indispensable for content-aware stylization.

\vspace{-1em}
\paragraph{Effect of Closed-Loop Reflection.}
The reflection loop is governed by the orchestrator's task-specific critique specification $\mathcal{C}$, iteratively evaluating intermediate outputs and appending corrective stages. Capped at $R_{\max}=3$, the loop converges within two iterations in 97\% of cases (average 1.56).
Without reflection (\textbf{w/o Reflection}), outputs remain coarse first drafts lacking nuanced brushwork and local balance (Fig.~\ref{fig:abla}). Reflection systematically refines lighting harmony (Fig.~\ref{fig:abla}(a)), sharpens facial linework and decorative elements (Fig.~\ref{fig:abla}(b)), and deepens atmospheric contrast (Fig.~\ref{fig:abla}(c)), lifting overall preference from 7.2\% to 88.7\% (Table~\ref{tab:abla}).
\section{Conclusion and Discussion}
\label{sec:conclusion}

We presented \sysname, a multi-agent framework that reframes arbitrary style transfer from statistical feature warping to an analyze--plan--execute--critique--revise reasoning workflow. Governed by a declarative preservation contract $\mathcal{K}$, an instance-conditioned orchestrator (DyMAG), and a closed-loop multi-agent system, \sysname captures high-level artistic composition, decorative motifs, and genre nuances while strictly protecting content identity. We demonstrate that test-time scaling over lightweight models yields superior artistic fidelity at lower cost than monolithic reasoning models, opening an reasoning-centric frontier for computational art.
While a full execution takes $\approx$40s due to multi-stage planning and reflection, we may use stage caching and speculative execution to promise acceleration routes.

\clearpage

{
    \small
    \bibliographystyle{ieeenat_fullname}
    \bibliography{AgenticST}
}

\clearpage
\renewcommand{\thepage}{S\arabic{page}}
\setcounter{page}{1}
\renewcommand{\thetable}{S\arabic{table}}
\setcounter{table}{0}
\renewcommand{\thefigure}{S\arabic{figure}}
\setcounter{figure}{0}
\maketitlesupplementary

\appendix

\section{System Notation and Configuration Reference}
\label{sec:supp-notation}

This section collates the mathematical notation, system hyperparameters, and qualitative evaluation configurations referenced throughout the main paper.

\noindent\textbf{Formal Notation.}
Table~\ref{tab:notation} provides a comprehensive glossary of symbols used across the \sysname framework (Sec.~3 of the main paper).

\begin{table}[!t]
\setlength{\abovecaptionskip}{3pt}
\setlength{\belowcaptionskip}{4pt}
\centering
\caption{Summary of formal notation used across the \sysname architecture.}
\label{tab:notation}
\small
\begin{tabularx}{\linewidth}{@{}lX@{}}
\toprule
\textbf{Symbol} & \textbf{Meaning} \\
\midrule
$\mathcal{I}$ & Input image bundle; for standard style transfer $\mathcal{I}=\{I_c,I_s\}$ \\
$I_c,\,I_s,\,\hat{I}$ & Content image, style reference image, and final stylized output \\
$\tau$ & Textual input specifying the task and optional user preferences \\
$\mathcal{F}_{\text{rules}}$ & Predefined repository of declarative task-rule and domain files \\
$A_{\text{rule}}$ & Task-aware rule injection agent (Sec.~3.3) \\
$\mathcal{R}$ & Global rule set, $\mathcal{R}=\mathcal{R}_{\text{file}}\cup\mathcal{R}_{\text{user}}$ \\
$A_{\mathrm{Orch}}$ & Image-aware orchestrator agent (Sec.~3.4) \\
$\Phi=(V,E)$ & Dynamic multi-agent graph (DyMAG) \\
$\phi_i \in V$ & The $i$-th agent node within DyMAG $\Phi$ \\
$\Sigma_i=(T_i,P_i,I_i)$ & AgentSchema of $\phi_i$: temperature, system prompt, input dependencies \\
$A_i$ & Output produced by node $\phi_i$ \\
$\mathcal{K}$ & Declarative preservation contract: $\{(g_j, \mathrm{keep}_j, \mathrm{change}_j)\}_{j=1}^M$ \\
$\mathcal{C}$ & Critique specification (evaluation rubric) emitted by $A_{\mathrm{Orch}}$ \\
$\mathcal{P}=\langle S_1,\dots,S_K\rangle$ & Executable multi-stage style transfer plan ($K$ stages) \\
$S_k$ & The $k$-th executable stage specification of plan $\mathcal{P}$ \\
$A_E,\,A_C,\,A_S$ & Execute, critique, and stage agents of the closed-loop MAS \\
$r,\,R_{\max}$ & Reflection loop index and maximum iteration ceiling ($R_{\max}=3$) \\
\bottomrule
\end{tabularx}
\end{table}

\noindent\textbf{Model Settings and Query Specifications.}
Table~\ref{tab:model_settings} details the foundation models, API temperatures, and query snapshots utilized across each functional agent within \sysname. All proprietary API queries were executed under fixed seed configurations where supported by the respective vendor endpoints.

\begin{table}[!t]
\setlength{\abovecaptionskip}{3pt}
\setlength{\belowcaptionskip}{4pt}
\centering
\caption{Model settings and hyperparameters used across the evaluation suite. All proprietary API endpoints were queried under a unified window (08/2026).}
\label{tab:model_settings}
\small
\resizebox{\columnwidth}{!}{
\begin{tabular}{llcc}
\toprule
\textbf{Functional Role} & \textbf{Model Backbone} & \textbf{Temperature} & \textbf{Query Window} \\
\midrule
Rule / Skill Selection & \texttt{gemini-2.5-flash} & 1.0 & 08/2026 \\
Orchestrator ($A_{\mathrm{Orch}}$) & \texttt{gemini-2.5-flash} & 1.0 & 08/2026 \\
Analysis Nodes ($\phi_i$) & \texttt{gemini-2.5-flash} & per-node & 08/2026 \\
Planner Node & \texttt{gemini-2.5-flash} & 0.7 & 08/2026 \\
Executor ($A_E$) & \texttt{gemini-2.5-flash-image} & per-stage & 08/2026 \\
Critic ($A_C$) / Stage ($A_S$) & \texttt{gemini-2.5-flash} & 1.0 & 08/2026 \\
\midrule
Open-weight Reasoning & \texttt{qwen-image-edit-2511} & 1.0 & 08/2026 \\
Open-weight Diffusion & \texttt{FLUX.1-Kontext} & default cfg & Local \\
\bottomrule
\end{tabular}}
\end{table}

\noindent\textbf{Preservation Policy Configurations.}
Table~\ref{tab:user_settings} records the specific qualitative cases where the expression-transfer policy was invoked under an alternative expression-adaptation policy override. Under this policy, facial expression is placed into $\mathrm{change}_j$ while subject identity and facial structure remain strictly in $\mathrm{keep}_j$. All other reported qualitative and quantitative results use the default conservative preservation policy ($\mathrm{keep}_j$ encompassing identity, facial structure, gaze, and eyelid state).

\begin{table}[!t]
\setlength{\abovecaptionskip}{3pt}
\setlength{\belowcaptionskip}{4pt}
\centering
\caption{Qualitative examples generated with the expression-transfer policy under an alternative expression-adaptation policy override. For these cases, expression is assigned to $\mathrm{change}_j$, while identity and facial structure remain in $\mathrm{keep}_j$. All other results use the default preservation policy.}
\label{tab:user_settings}
\small
\resizebox{\columnwidth}{!}{
\begin{tabularx}{\linewidth}{@{}llX@{}}
\toprule
\textbf{Figure} & \textbf{Case Panel} & \textbf{Instruction added to $\mathcal{R}_{\text{user}}$} \\
\midrule
Fig.~1(a) & Case 1 & \texttt{pay attention to the facial details transfer} \\
Fig.~1(a) & Case 2 & \texttt{pay attention to the facial details transfer} \\
Fig.~1(a) & Case 4 & \texttt{pay attention to the facial details transfer} \\
Fig.~2 & Row 3, Col.~4 & \texttt{pay attention to the facial details transfer} \\
Fig.~2 & Row 3, Col.~8 & \texttt{pay attention to the facial details transfer} \\
Fig.~\ref{fig:ip} & Panel (b) & \texttt{pay attention to the facial details transfer} \\
\midrule
All other figures & All panels & None (default preservation policy) \\
\bottomrule
\end{tabularx}}
\end{table}

\noindent\textbf{Eyelid-State Preservation Benchmark.}
Table~\ref{tab:expression_control} provides the detailed counts for eyelid-state agreement over the 60-pair portrait evaluation set.

\section{Declarative Rule Architecture and Structured Schemas}
\label{sec:supp-schemas}

\begin{table}[!t]
\setlength{\abovecaptionskip}{3pt}
\setlength{\belowcaptionskip}{4pt}
\centering
\caption{Eyelid-state compliance under the default preservation policy over the 60-pair evaluation suite ($10\times 6$ styles). ``Face found'' indicates successful landmark detection. ``Matches content'' indicates exact open/closed agreement with the source photograph.}
\label{tab:expression_control}
\small
\resizebox{\columnwidth}{!}{
\begin{tabular}{lccc}
\toprule
\textbf{Method} & \textbf{Total Outputs} & \textbf{Face Detected} & \textbf{Matches Content} \\
\midrule
Direct, minimal prompt & 60 & 49 & 49/49 (100\%) \\
Direct, strong prompt & 60 & 52 & 52/52 (100\%) \\
Single-agent CoT & 60 & 47 & 45/47 (96\%) \\
Generic self-refinement & 60 & 48 & 48/48 (100\%) \\
\textbf{\sysname (ours)} & 60 & 39 & \textbf{39/39 (100\%)} \\
\bottomrule
\end{tabular}}
\end{table}

\sysname decouples domain expertise and task boundaries from neural model weights via declarative rule files. Each rule file $\mathcal{F} \in \mathcal{F}_{\text{rules}}$ is structured as a typed YAML schema containing:
\begin{enumerate}[leftmargin=*]
    \item \textbf{Task Schema}: Declares the unique task identifier, expected input/output modalities, and the boundaries of admissible versus forbidden operations.
    \item \textbf{Criteria \& Constraints}: Formulates invariant preservation objectives, regional preservation bounds, and aesthetic quality bounds.
    \item \textbf{Priorities \& Guardrails}: Establishes priority weightings for resolving conflicts between competing stylistic dimensions (e.g., whether composition overrides color harmonization).
\end{enumerate}

\noindent\textbf{Preservation Contract Specification.}
The preservation contract $\mathcal{K} = \{(g_j, \mathrm{keep}_j, \mathrm{change}_j)\}_{j=1}^M$ is formally instantiated as a Pydantic object emitted by the content analysis node. Listing~\ref{lst:contract_schema} provides the schema representation.

\begin{mylisting}{lst:contract_schema}{Preservation Contract Pydantic Schema}
from pydantic import BaseModel, Field
from typing import List, Literal

class RegionPreservationRule(BaseModel):
    region_id: str = Field(description="Semantic region name (e.g. face, hair, outfit, background)")
    keep_attributes: List[str] = Field(description="Attributes that MUST remain invariant (identity, pose, spatial layout)")
    change_attributes: List[str] = Field(description="Attributes that the plan explicitly transforms (brushwork, palette, ornamentation)")
    priority_level: Literal["critical", "high", "medium", "flexible"]

class PreservationContract(BaseModel):
    task_intent: str
    target_style_genre: str
    region_rules: List[RegionPreservationRule]
    global_preservation_notes: str
\end{mylisting}

\noindent\textbf{Critique Specification ($\mathcal{C}$) Schema.}
Listing~\ref{lst:critique_schema} presents the critique specification schema emitted by the orchestrator agent $A_{\mathrm{Orch}}$, which parameters $A_C$ during closed-loop reflection.

\begin{mylisting}{lst:critique_schema}{Critique Specification Schema}
class CritiqueDimension(BaseModel):
    criterion_name: str
    target_description: str
    failure_indicators: List[str]
    weight: float

class CritiqueSpecification(BaseModel):
    case_summary: str
    rubric: List[CritiqueDimension]
    acceptance_threshold: float = Field(ge=0.0, le=1.0)
    max_reflection_steps: int = 3
\end{mylisting}

\section{System Prompts and Baseline Protocols}
\label{sec:supp-prompts}

To guarantee full experimental reproducibility, this section documents the verbatim system instructions used across \sysname and all comparison baselines.

\subsection{Orchestrator System Prompt}
Listing~\ref{lst:orch_prompt} reproduces the core system prompt given to the Image-Aware Orchestrator Agent $A_{\mathrm{Orch}}$.

\begin{mylisting}{lst:orch_prompt}{Orchestrator Agent ($A_{\mathrm{Orch}}$) System Prompt}
You are the Master Orchestrator for AgenticST, an expert multi-agent artistic style transfer system.
Your responsibility is NOT to perform image generation directly, but to design a customized, pair-specific Dynamic Multi-Agent Graph (DyMAG) and an actionable multi-stage transfer plan.

Given:
1. Content Image (I_c) and Style Reference Image (I_s).
2. Declarative Rule Set (R) containing task definitions, invariance constraints, and user preferences.

You must execute the following reasoning stages:
1. DECOMPOSE: Inspect the style reference. Identify whether its salient essence lies in:
   - Compositional structure / negative space / blankness.
   - Distinctive decorative motifs / ornamentation / line art.
   - Brushstroke morphology / impasto texture / wash bleeding.
   - Palette harmony and emotional atmosphere.
2. PRESERVE: Formulate the Preservation Contract (K). Explicitly declare per semantic region (face, subject silhouette, background) what MUST be kept and what MUST be restyled.
3. GRAPH SYNTHESIS: Instantiate specialized agent nodes (e.g., MotifAnalyzer, PaletteExtractor, LayoutPlanner) with individual temperatures, custom prompts, and directed dependencies.
4. PLAN COMPILATION: Output a concise, ordered sequence of executable generation stages P = <S_1, ..., S_K>. Each stage must specify inputs (raw pixel tags), operations, and regional guardrails.
5. CRITIQUE SPECIFICATION: Emit rubric C tailored to this exact pair for the reflection critic.
\end{mylisting}

\subsection{Baseline Prompting Protocols}
To ensure fair comparison, all MLLM baselines were queried using identical model endpoints and decoding settings.

\noindent\textbf{Direct Minimal Prompt Baseline:}
\begin{quote}
\tt\small
``Transfer the style of the style image to the content image.''
\end{quote}

\noindent\textbf{Direct Strong Prompt Baseline:}
\begin{quote}
\tt\small
``You are an expert artist performing style transfer. Transfer the style of the provided style image onto the content image while carefully preserving the underlying subject identity, pose, and spatial structure of the content image. Specifically attend to: (1) color palette and lighting tones; (2) brushwork texture and stroke characteristics; (3) key decorative motifs and graphic line styles; and (4) the overall artistic mood and composition balance. Output the final stylized image directly.''
\end{quote}

\begin{figure*}[t]
    \centering
    \includegraphics[width=\linewidth]{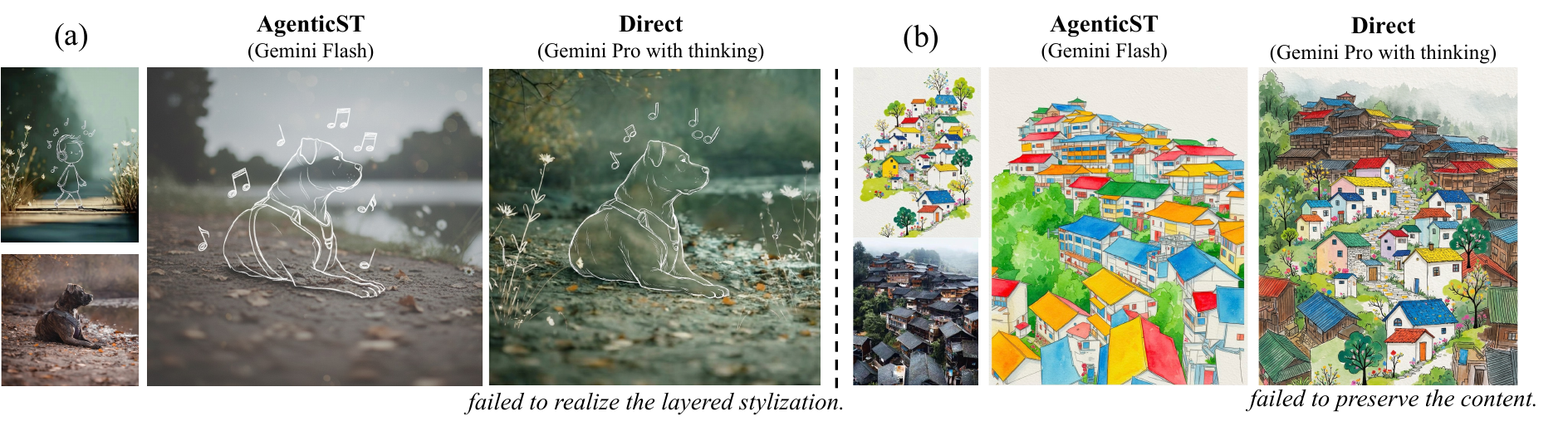}
    \caption{Focused visual comparison between \sysname (powered by the lightweight Gemini-2.5-Flash backbone) and the direct single-pass output of Gemini Pro with thinking~\cite{google2025proimage}. Even when provisioned with extensive test-time thinking tokens, the monolithic single-pass model fails to isolate and synthesize layered artistic attributes (e.g., negative space, ink dilution gradients, and delicate line work), frequently collapsing into washed-out or flat outputs. \sysname orchestrates multi-stage synthesis to preserve fine facial features while faithfully transferring high-level stylistic traits, at approximately half the total computational cost (Table~\ref{tab:efficiency} of the main paper).}
    \label{fig:pro-flash}
\end{figure*}

\begin{figure*}[t]
    \centering
    \includegraphics[width=0.92\linewidth]{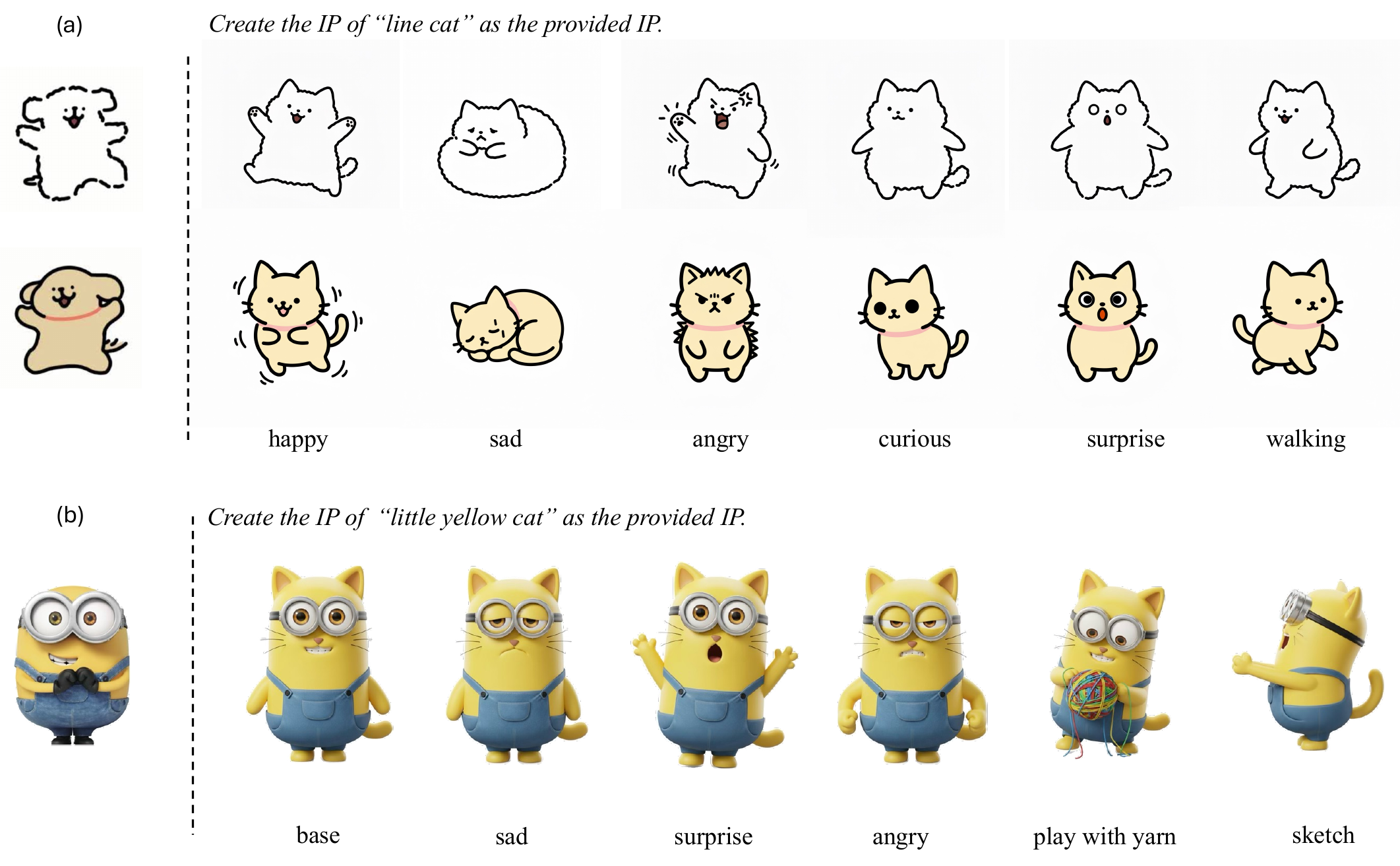}
    \caption{Extensibility demonstration: Character IP creation enabled by injecting declarative rule file $\mathcal{F}_{\text{IP}}$. The goal is to extract the distinctive artistic design language and proportions of a reference IP character (leftmost column) and generate new character identities (e.g., cat, dog) in consistent poses and emotional expressions. This task requires decoupling design conventions from subject identity, demonstrating that \sysname adapts to new creative domains without architectural modification.}
    \label{fig:ip}
\end{figure*}

\section{Extended Qualitative Gallery}
\label{sec:supp-gallery}

\subsection{Comparison with Monolithic Reasoning Models}
Figure~\ref{fig:pro-flash} provides a detailed visual comparison between \sysname (driven by Gemini-2.5-Flash) and Gemini Pro with thinking enabled~\cite{google2025proimage}. Despite the substantially higher parameter scale and inference cost of Gemini Pro, its single-pass generation exhibits noticeable structural collapse and incomplete stylistic integration. In contrast, \sysname's multi-agent orchestration decomposes the problem into structured sub-tasks, yielding sharp, aesthetically compelling stylizations.

\subsection{Character IP Creation}
\begin{figure*}[!t]
    \centering
    \includegraphics[width=0.92\linewidth]{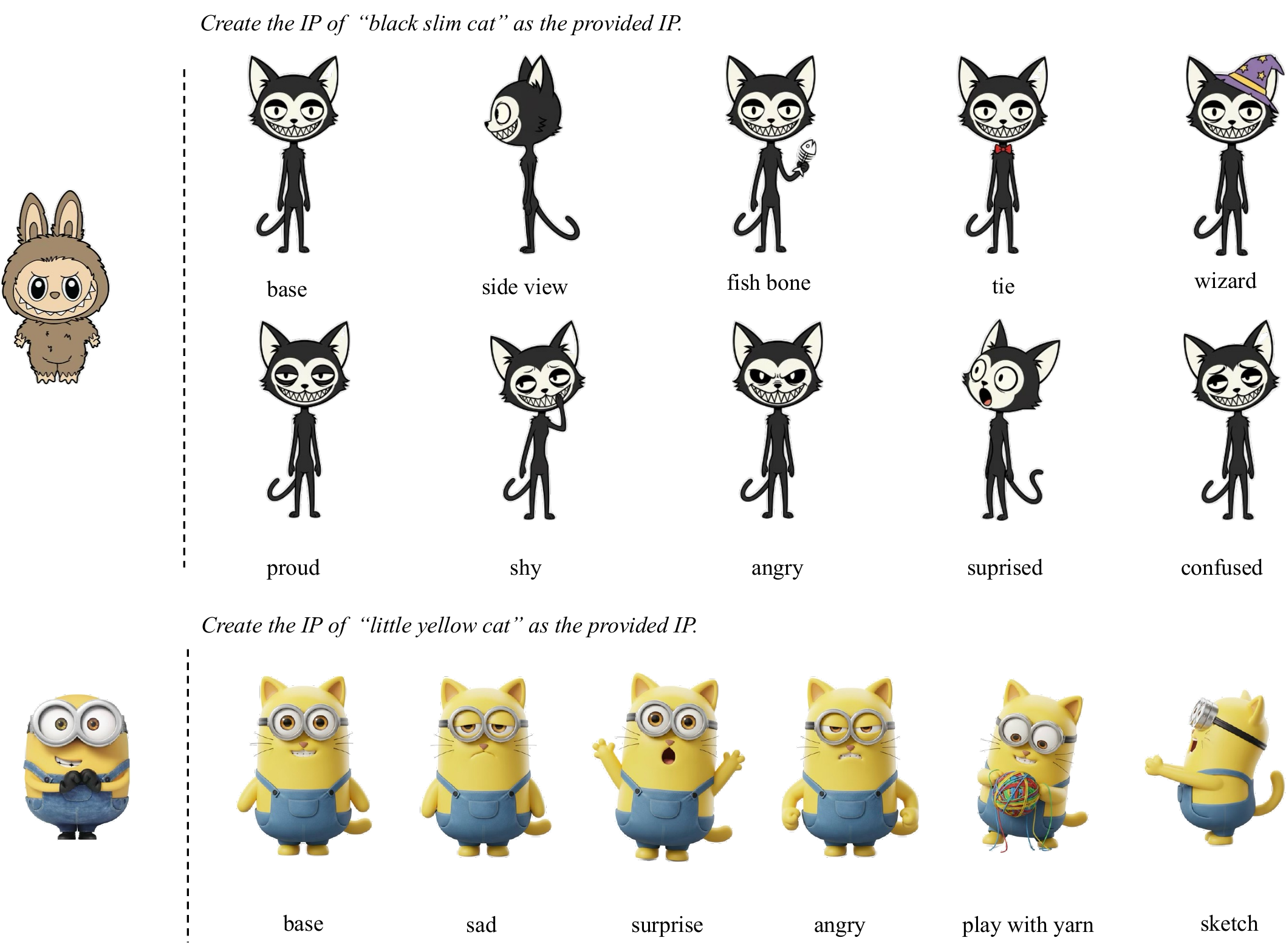}
    \caption{Additional character IP generation cases enabled by rule file $\mathcal{F}_{\text{IP}}$. Starting from a reference mascot (e.g., Labubu or Minion), \sysname extracts its proportion, facial design language, and costume semantics, synthesizing novel character identities (e.g., ``black slim cat'', ``little yellow cat'') across consistent poses and expressive states under the same staged plan.}
    \label{fig:sup-ip}
\end{figure*}

Figure~\ref{fig:ip} and Figure~\ref{fig:sup-ip} present qualitative results for the IP Creation task enabled by rule file $\mathcal{F}_{\text{IP}}$. Starting from a reference mascot (e.g., Labubu or Minion), \sysname extracts its proportion, facial design language, and costume semantics, synthesizing novel character identities (e.g., ``black slim cat'', ``little yellow cat'') across consistent poses and expressive states under the same staged plan.

\subsection{Reasoning Backbone Substitution}
\begin{figure}[h]
    \centering
    \includegraphics[width=\linewidth]{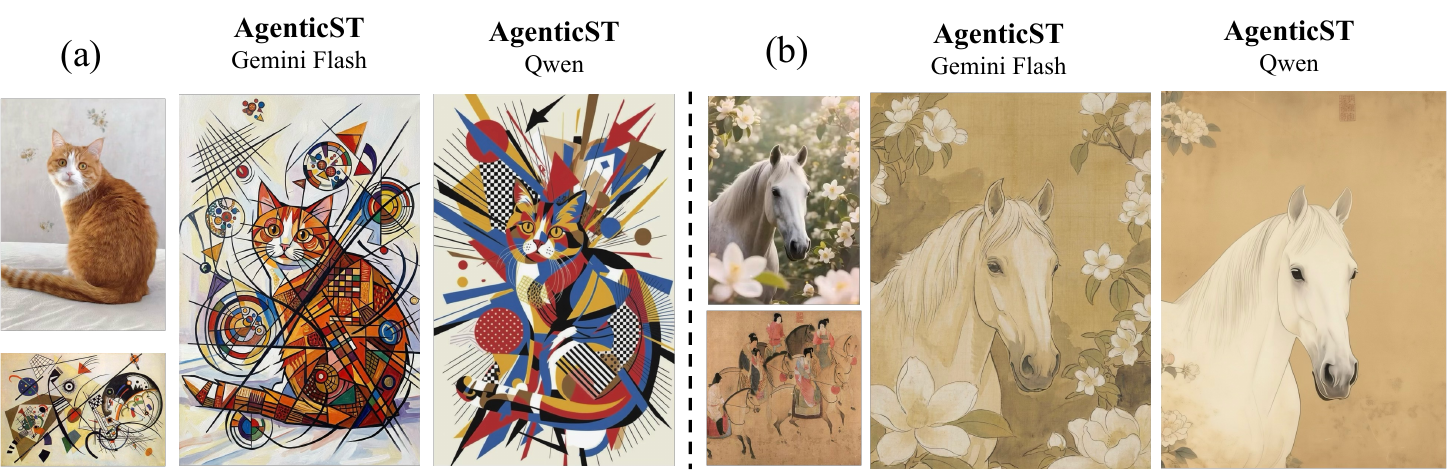}
    \caption{Reasoning backbone substitution. Replacing the proprietary understanding backbone with open-weight Qwen3-VL~\cite{qwen3-vl} while holding the generator fixed yields comparable stylistic fidelity, confirming that \sysname is not tied to a single proprietary vendor.}
    \label{fig:qwen}
\end{figure}

Figure~\ref{fig:qwen} demonstrates the model-agnostic generality of \sysname when replacing the proprietary understanding model with the open-weight qwen-image-edit-2511~\cite{qwenedit}. The generated plans and stylized outputs exhibit near-identical quality and adherence to target aesthetics.

\begin{figure}[h]
    \centering
    \includegraphics[width=\linewidth]{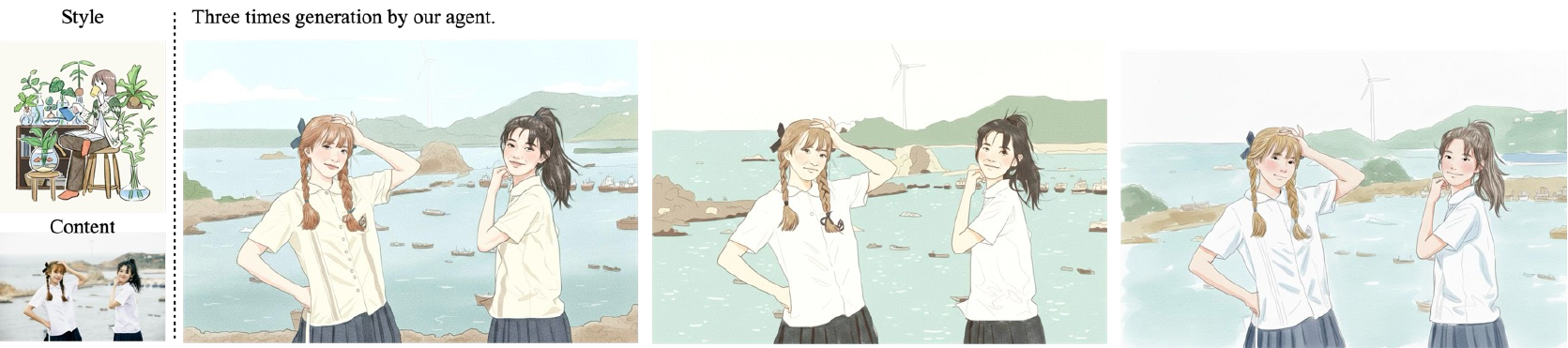}
    \caption{Repeatability analysis across multiple stochastic runs. \sysname produces consistently stylized outputs while offering controllable stylistic variations across seeds.}
    \label{fig:repeat}
\end{figure}

\subsection{Stochastic Consistency and Repeatability}
Figure~\ref{fig:repeat} illustrates repeated generation runs under identical input pairs. While single-pass diffusion baselines frequently suffer from extreme output variance or catastrophic quality collapse across seeds, \sysname's closed-loop reflection enforces strict adherence to the preservation contract, ensuring high reliability.

\subsection{Comprehensive Benchmark Comparison Across 13 Baselines}
\label{sec:supp-com-gallery}
\begin{figure*}[p]
    \centering
    \includegraphics[width=\linewidth]{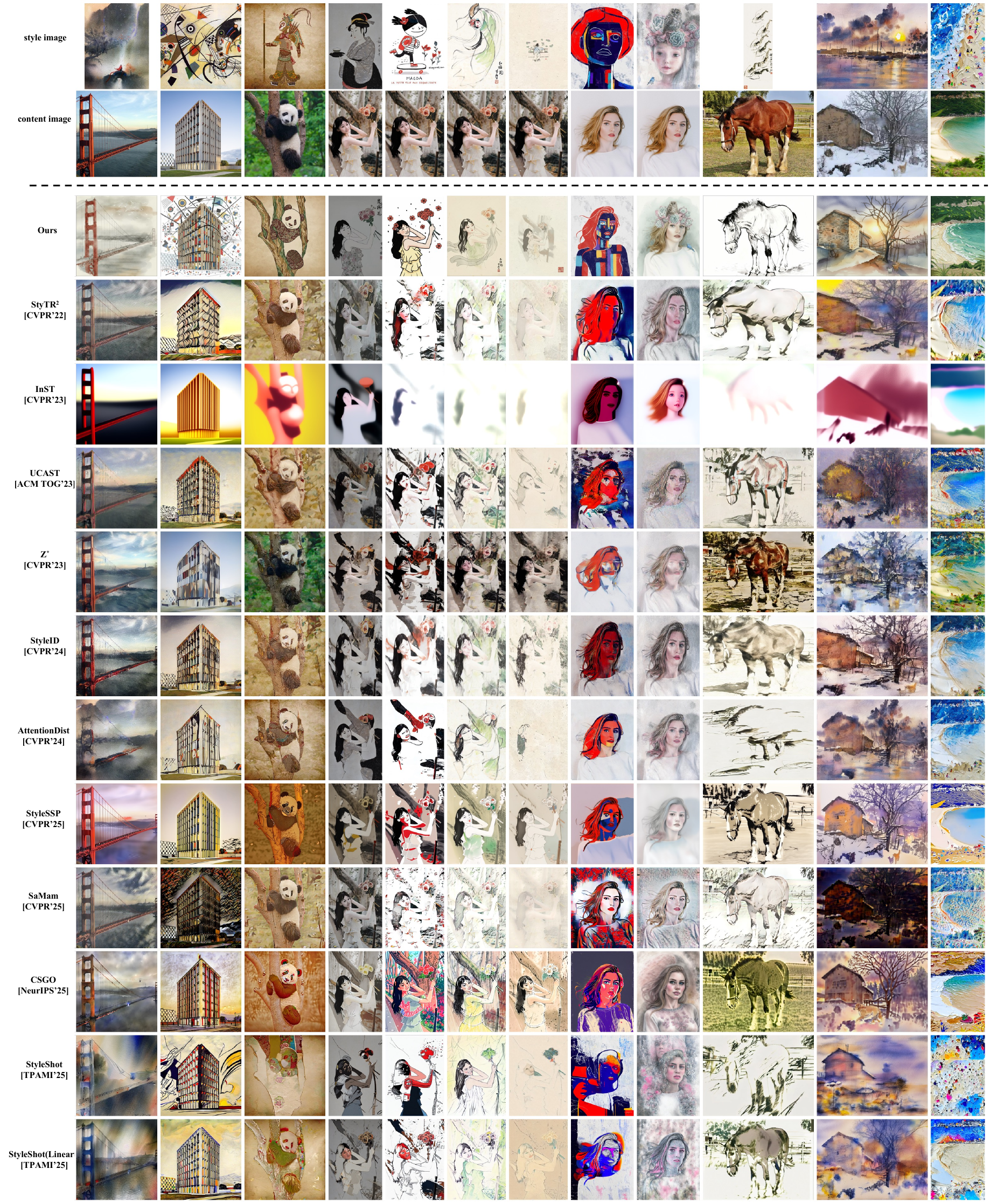}
    \caption{Comprehensive qualitative comparison against 11 published style-transfer methods across 12 diverse content--style pairs. Baseline approaches either fail to capture higher-level artistic motifs or severely degrade content geometry, while \sysname consistently produces harmonious, aesthetically superior results.}
    \label{fig:sup-com}
\end{figure*}

Figure~\ref{fig:sup-com} presents an extensive qualitative gallery spanning 12 diverse content--style pairs across all 13 comparison methods (StyTr$^2$, InST, UCAST, $Z^*$, StyleID, AttentionDistill, StyleSSP, SaMam, CSGO, StyleShot, and StyleShot-Lineart).
Across diverse content domains (portraits, animals, architectural structures, and natural scenery) and varied artistic media (Chinese ink painting, puppet rendering, Japanese woodblock prints, impressionist oil, and abstract geometric art), baseline methods frequently suffer from either structural collapse, texture bleeding, or foreground/background confusion. In contrast, \sysname consistently synthesizes harmonious, content-aware artworks that balance high-level decorative motifs with strict geometric fidelity.

\section{Detailed Stylistic Dimension Breakdown}
\label{sec:supp-dimensions}

Table~\ref{tab:style_by_dim} reports the forced pairwise comparison win rates decomposed across six distinctive stylistic genres (10 image pairs per genre, evaluated in both presentation orders). \sysname maintains a statistically significant advantage ($p<0.05$) across five of the six dimensions. On impasto brushwork, the advantage is a statistical tie ($19$--$14$, $p=0.487$), which aligns with our theoretical expectation: generative re-synthesis reconstructs scenes under semantic artistic priors, making it well-suited for composition and motifs, whereas classical feature-statistics methods excel at surface texture warping.

\begin{table}[!t]
\setlength{\abovecaptionskip}{3pt}
\setlength{\belowcaptionskip}{4pt}
\centering
\caption{\sysname against the pooled field, decomposed by the stylistic dimension of the pair ($10$ image pairs per dimension, $20$ comparisons per pair). An (image pair, opponent) unit is counted as a win only when both presentation orders agree. $p$ is computed via a two-sided sign test over image pairs.}
\label{tab:style_by_dim}
\small
\resizebox{\columnwidth}{!}{
\begin{tabular}{lccc}
\toprule
\textbf{Stylistic Dimension} & \textbf{Win--Loss--Tie} & \textbf{$p$-value} & \textbf{vs.\ Single CoT} \\
\midrule
Layered line art over photograph & 31--8--1  & $<0.001$ & 8--2--0 \\
Ink wash, negative space & 30--4--6  & $<0.001$ & 5--2--3 \\
Geometric abstraction & 28--6--6  & $<0.001$ & 6--2--2 \\
Flat colour-block silhouette & 22--8--10 & 0.016    & 3--4--3 \\
Proportion and cartoon line art & 22--9--9  & 0.029    & 4--4--2 \\
Impasto brushwork and atmosphere & 19--14--7 & 0.487    & 3--5--2 \\
\bottomrule
\end{tabular}}
\end{table}

\section{Computational Complexity and Cost Breakdown}
\label{sec:supp-cost}

Table~\ref{tab:cost_breakdown} provides a detailed cost and token consumption breakdown measured over 52 benchmark tasks ($161$ total executed stages). On average, each style transfer task executes $3.10$ generation calls and consumes $6{,}895$ input tokens and $2{,}310$ output tokens for analysis, planning, and reflection.

\begin{table}[!t]
\setlength{\abovecaptionskip}{3pt}
\setlength{\belowcaptionskip}{4pt}
\centering
\caption{Detailed computational consumption and pricing derivation per stylization task. Priced according to published public API rates: \$0.04 per image generation (Flash-Image), \$0.24 per image generation (Gemini Pro), and standard text token rates.}
\label{tab:cost_breakdown}
\small
\resizebox{\columnwidth}{!}{
\begin{tabular}{lcccc}
\toprule
\textbf{Pipeline Phase} & \textbf{Calls} & \textbf{In Tokens} & \textbf{Out Tokens} & \textbf{Phase Cost} \\
\midrule
Task-aware Rule Injection & 1.0 & 1,240 & 310 & \$0.0006 \\
Orchestration \& DyMAG & 1.0 & 2,850 & 820 & \$0.0018 \\
Execution ($A_E$) & 3.1 & 1,420 & 450 & \$0.1240 \\
Critique ($A_C$) \& Reflection & 1.6 & 1,385 & 730 & \$0.0025 \\
\midrule
\textbf{Total Pipeline (\sysname)} & \textbf{6.7} & \textbf{6,895} & \textbf{2,310} & \textbf{\$0.1289} \\
\midrule
\textbf{Gemini Pro (Single Pass)} & 1.0 & 1,850 & 1,200 & \$0.2440 \\
\bottomrule
\end{tabular}}
\end{table}

\section{Evaluation Protocols and Third-Party Aesthetic Metrics}
\label{sec:supp-artimuse}

\noindent\textbf{Traditional Automatic Style Transfer Benchmarks.}
As reported in Table~1 of the main paper, \sysname decisively outperforms all 13 comparison methods across all five classical metrics (LPIPS, CLIP-I, CSD, ArtFID, and FID) over the 800-pair evaluation suite.

\noindent\textbf{ArtiMuse-10K Aesthetic Benchmark.}
To avoid benchmark bias, we evaluate all methods using ArtiMuse~\cite{cao2025_artimuse}, a state-of-the-art multimodal aesthetic assessment model fine-tuned on 10,000 professional artist-annotated artworks. ArtiMuse computes calibrated scores (0--100) across five orthogonal dimensions: (1) Content Preservation, (2) Style Faithfulness, (3) Artifact Quality, (4) Overall Aesthetic Score, and (5) Holistic Perceptual Score. The results, summarized in Table~\ref{tab:artmuse_main}, demonstrate that \sysname leads across all aesthetic dimensions.

\begin{table}[t]
\setlength{\abovecaptionskip}{2pt}
\setlength{\belowcaptionskip}{2pt}
\centering
\caption{Independent assessment by ArtiMuse~\cite{cao2025_artimuse}, an art-evaluation model trained for aesthetic and stylistic judgement, applied to our results and to eleven published style-transfer methods together with two direct MLLM baselines. Scores are out of $100$; higher is better.}
\label{tab:artmuse_main}
\small
\resizebox{\columnwidth}{!}{
\begin{tabular}{lccccc}
\toprule
\textbf{Method} & \textbf{Content pres.} & \textbf{Style faith.} & \textbf{Artifact qual.} & \textbf{Aesthetic} & \textbf{Overall} \\
\midrule
StyTr$^2$~\cite{stytr2}            & 41.53 & 46.68 & 48.32 & 47.92 & 46.46 \\
InST~\cite{zhang2023InST}          & 24.45 & 29.41 & 34.83 & 43.13 & 32.92 \\
UCAST~\cite{zhang2023ucast}        & 45.70 & 59.77 & 56.04 & 58.18 & 53.27 \\
Z$^*$~\cite{zstar}                 & 42.27 & 55.87 & 53.01 & 53.36 & 50.65 \\
StyleID~\cite{styleij}             & 56.48 & 63.27 & 59.51 & 57.24 & 58.62 \\
StyleShot~\cite{styleshot}         & 44.12 & 64.19 & 58.68 & 50.39 & 57.00 \\
StyleShot-Lineart~\cite{styleshot} & 46.84 & 58.25 & 55.48 & 53.30 & 53.76 \\
AttentionDistill~\cite{attentiondi}& 51.75 & 64.49 & 58.75 & 58.84 & 59.32 \\
SaMam~\cite{liu2025samam}          & 47.17 & 53.27 & 51.69 & 50.75 & 51.17 \\
StyleSSP~\cite{xu2025stylessp}     & 48.21 & 58.48 & 54.71 & 51.69 & 54.50 \\
CSGO~\cite{xing2025csgo}           & 47.97 & 56.88 & 53.30 & 51.92 & 53.87 \\
\midrule
Doubao~\cite{seedream2025seedream} & 61.20 & 60.20 & 57.98 & 56.45 & 61.84 \\
Gemini~\cite{google2025geminiimage}& 59.79 & 60.29 & 58.76 & 54.81 & 59.76 \\
\textbf{\sysname (Ours)}           & \textbf{65.22} & \textbf{70.72} & \textbf{64.70} & \textbf{59.64} & \textbf{67.35} \\
\bottomrule
\end{tabular}}
\vspace{-0.5em}
\end{table}

\noindent\textbf{User Study Questionnaire.}
Our subjective user study presented participants with four randomized, anonymous candidate stylizations for each of 25 independent test cases (89 total valid responses). For each case, users answered four single-choice questions:
\begin{enumerate}[leftmargin=*]
    \item \emph{Which image best preserves the key identity, pose, and structure of the content photograph?}
    \item \emph{Which image most faithfully captures the artistic essence, brushwork, and motifs of the style painting?}
    \item \emph{Which image exhibits the highest visual fidelity and fewest unnatural artifacts?}
    \item \emph{Considering both content preservation and style expression, which image is your overall favorite?}
\end{enumerate}
All responses were aggregated across participants and reported as vote percentages in Table~\ref{tab:user_study} of the main paper.

\subsection{Case Studies of ArtiMuse Aesthetic Reasoning}
\label{sec:supp-artimuse-cases}
\begin{figure*}[t]
    \centering
    \includegraphics[width=\linewidth]{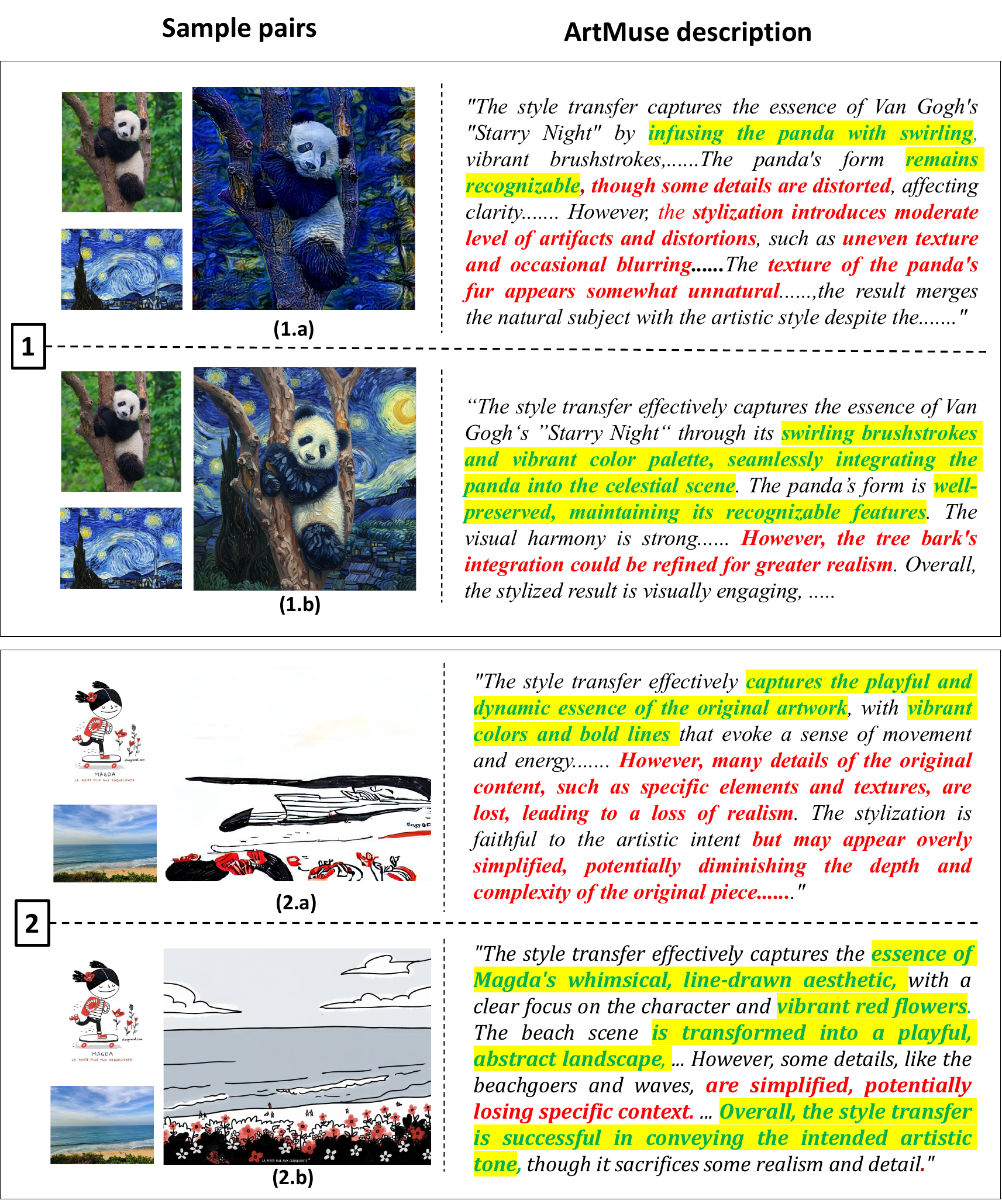}
    \caption{Representative diagnostic commentary and evaluations generated by the third-party ArtiMuse aesthetic assessment model~\cite{cao2025_artimuse}. Images (1.a) and (2.a) are selected from baseline methods (StyTr$^2$ and StyleShot), while images (1.b) and (2.b) are generated by \sysname. For enhanced interpretability, phrases expressing positive aesthetic evaluations are highlighted in \textbf{green}, whereas phrases identifying stylistic failure modes or structural distortions are highlighted in \textbf{red}.}
    \label{fig:sup-artmuse}
\end{figure*}

To demonstrate the diagnostic grounding and interpretability of ArtiMuse~\cite{cao2025_artimuse}, Figure~\ref{fig:sup-artmuse} provides representative diagnostic comments generated by ArtiMuse across comparative stylizations.
For each case, the model verbalizes distinct aesthetic dimensions: segments expressing positive stylistic traits (e.g., successful brushwork infusion, celestial atmosphere integration) are highlighted in green, while segments identifying distortions, unnatural fur textures, or loss of detail are highlighted in red.
The feedback demonstrates that ArtiMuse systematically evaluates higher-level visual harmony and rewards \sysname's balanced motif synthesis over shallow baseline distortions.

\section{Extended Methodological and Experimental Analyses}
\label{sec:supp-extended-analyses}

\subsection{Output Framing Confound and the Restricted Cut}
\label{sec:supp-framing}
Contemporary image generation backends do not expose explicit aspect-ratio controls and default to adopting the canvas dimensions of the final conditioning image reference. In our benchmarking across 300 outputs:
\begin{itemize}[leftmargin=*]
    \item Single-pass and self-refinement baselines adopt the aspect ratio of the style artwork in $95$--$100\%$ of cases, frequently re-cropping the content subject.
    \item \sysname preserves the original aspect ratio of the content photograph in $30\%$ of cases.
\end{itemize}
Because pairwise evaluators systematically penalize candidates whose canvas shape deviates from the competing option, we report two evaluation cuts in Table~\ref{tab:style_ab} of the main text: (1) all 60 pairs, and (2) a restricted cut of 40 pairs where all evaluated methods produced identical output aspect ratios. In 17 of the 20 excluded pairs, \sysname was the sole method reproducing the content aspect ratio. Both cuts yield consistent conclusions ($71\%$ vs.\ $75\%$ win rate, Bradley--Terry $1.89$ vs.\ $2.12$).

\subsection{Methodological Analysis of General-Purpose Agentic Baselines}
\label{sec:supp-idea2img}
In our backbone-controlled evaluation (Table~\ref{tab:agentic} of the main paper), Idea2Img~\cite{yang2024idea2img} achieved a win rate of $4\%$. As stated in the main paper, this outcome reflects fundamental task mismatch rather than poor agent orchestration:
\begin{enumerate}[leftmargin=*]
    \item \textbf{Objective divergence}: Idea2Img is architected to optimize text-to-image prompts until the generated image aligns with an abstract textual idea. Driven by style-transfer inputs, it treats the prompt as a creative canvas to re-generate novel scenes rather than preserving content layout.
    \item \textbf{Input pre-processing}: Idea2Img's official pipeline forcibly reshapes all input imagery to square aspect ratios, penalizing it under comparative framing evaluation.
\end{enumerate}
This result underscores that general-purpose generative agents cannot serve as drop-in arbitrary style transfer solutions without domain-specific graph topology and preservation contracts.

\subsection{Style Image Visibility Ablation During Execution}
\label{sec:supp-textonly}
To investigate whether continuous style image pixels remain essential once the orchestrator has compiled the plan $\mathcal{P}$, we replayed identical execution plans across two arms: (1) declaring and providing raw style reference pixels to generator calls, versus (2) withholding the style image and driving the generator entirely via the plan's discrete text instructions.
Judged under our forced pairwise comparison protocol across 28 paired evaluations (7 image pairs), the pixel-conditioned arm was preferred in 9 of 14 decisive trials ($p=0.69$, statistically indistinguishable from a tie). This indicates that \sysname's multi-stage plan captures and conveys the overwhelming majority of stylistic instructions, demonstrating the representational richness of the plan itself.

\subsection{Visual Analysis of Model-Agnostic Plan Replay}
\label{sec:supp-plan-replay}
\begin{figure*}[t]
    \centering
    \includegraphics[width=\linewidth]{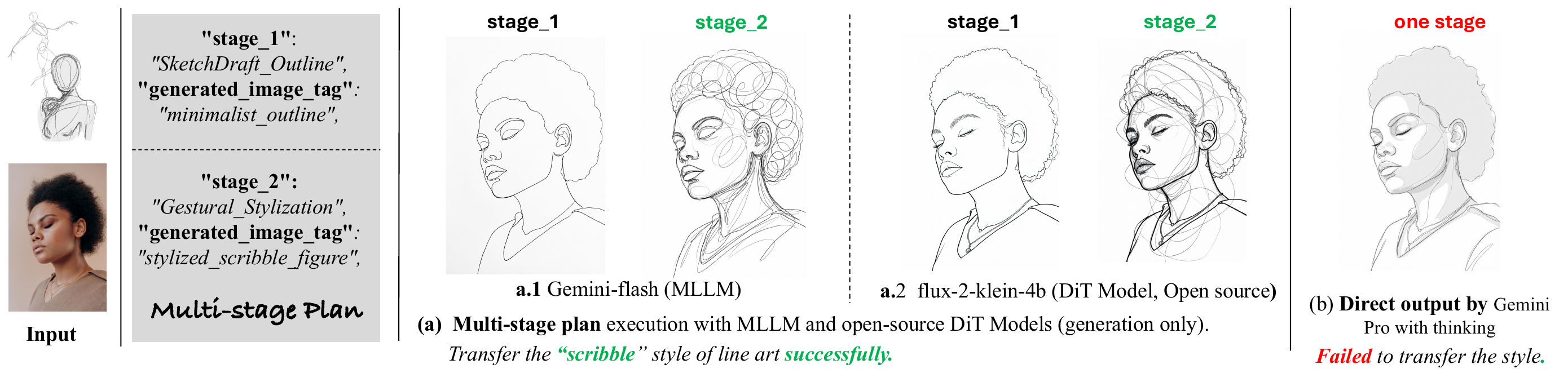}
    \caption{Visual progression of model-agnostic plan replay across disparate architectures. Guided by \sysname's compiled multi-stage plan $\mathcal{P}$, both MLLM generators (Gemini-Flash, a.1) and open-weight diffusion backends (\texttt{FLUX.2-Klein-4B}, a.2) successfully synthesize challenging gestural ``scribble'' line art across progressive stages. In contrast, monolithic models querying a single pass (Gemini Pro with thinking, b) fail to synthesize the gestural style language.}
    \label{fig:plan_transfer}
\end{figure*}

To substantiate the claim that \sysname's compiled plans $\mathcal{P} = \langle S_1, \dots, S_K \rangle$ function as architecture-agnostic visual intermediate representations (Sec.~4.4 and Table~5 of the main paper), Figure~\ref{fig:plan_transfer} visualizes the multi-stage execution progression across disparate generation backends on an intricate gestural line-art task (``scribble'' style). 
While monolithic reasoning models with thinking (Gemini Pro) attempt the stylization in a single unguided pass and fail to reproduce the signature scribble texture (Figure~\ref{fig:plan_transfer}(b)), our compiled plan successfully steers both native MLLM backends (Gemini-Flash, Figure~\ref{fig:plan_transfer}(a.1)) and open-weight diffusion backends (\texttt{FLUX.1-Kontext}, Figure~\ref{fig:plan_transfer}(a.2)). In both architectures, the plan guides the generator through orderly stages: first establishing skeletal minimalist facial contours ($S_1$), and subsequently applying expressive, gestural scribble linework ($S_2$) without ever observing the raw style reference image. This confirms that the compiled plan functions as an effective, model-agnostic visual program.

\end{document}